\documentclass[10pt,twocolumn,letterpaper]{article}

\usepackage[pagenumbers]{cvpr} 

\definecolor{cvprblue}{rgb}{0.21,0.49,0.74}
\usepackage[pagebackref,breaklinks,colorlinks,allcolors=cvprblue]{hyperref}
\usepackage{makecell}
\usepackage{xcolor,graphicx, tikz}

\def\confName{CVPR}
\def\confYear{2027}

\title{SNAP4D: Dual Surface and Appearance Representation for Online 4D Non-rigid Reconstruction from an RGB-D Camera}

\author{
Hamza Pehlivan \quad
Lin Geng Foo \quad
Vladislav Golyanik \quad
Marc Habermann \quad
Christian Theobalt \medskip\\
Max Planck Institute for Informatics, Saarland Informatics Campus
}

\newcommand{\insertteaser}{%
  \centering
  \vspace{-1.0em}
  \includegraphics[width=\textwidth]{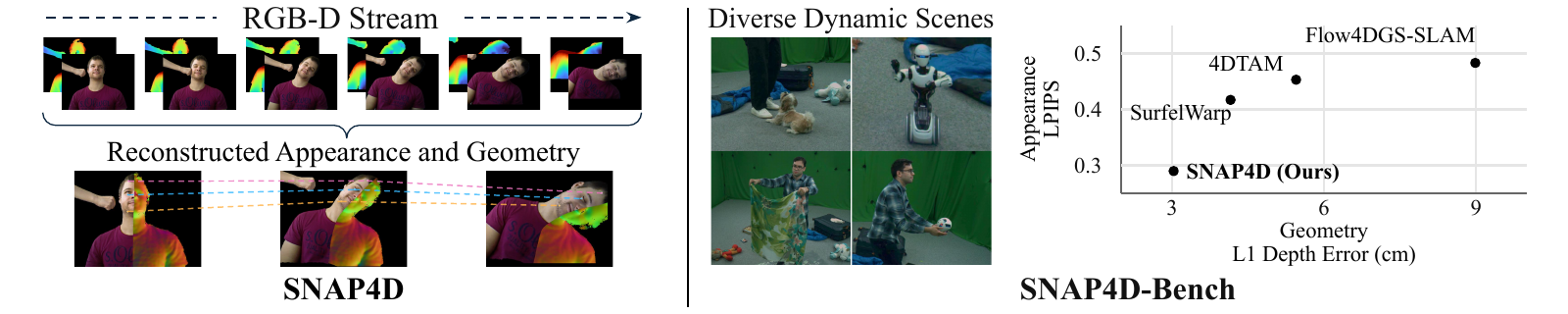}%
  \captionsetup{hypcap=false}
  \captionof{figure}{
\textbf{Left:} Given an RGB-D stream, SNAP4D tracks the deforming surface and reconstructs its geometry and appearance online.
Colored lines connect corresponding surface primitives across time; each reconstruction shows appearance and surface normal visualizations.
\textbf{Right:} SNAP4D-Bench contains diverse dynamic scenes with reference camera pose, reference geometry, and independent novel views.
On this benchmark, SNAP4D achieves lower depth L1 error and LPIPS than the compared methods.
}
    \vspace{1.0em}
  \label{fig:teaser}%
}

\begin{document}
\twocolumn[{%
  \renewcommand\twocolumn[1][]{#1}%
  \maketitle
  \insertteaser
}]
{\setlength{\parskip}{0pt}%
\begin{abstract}
Online 4D reconstruction of dynamic scenes from a handheld RGB-D camera has seen significant progress.
However, recovering dense geometry and high-quality appearance at the same time remains challenging.
Fusion-based methods recover non-rigid surfaces but offer limited appearance modeling, while Gaussian-based methods achieve high-quality appearance but favor render-related objectives, losing geometric detail. 
We therefore present SNAP4D, an online 4D reconstruction method built around a Gaussian family representation that combines persistent, trackable surface-anchored Gaussians with flexible, expressive appearance-residual Gaussians attached to the surface.
We further introduce an online surface-and-appearance update that estimates motion, fuses geometry, and refines appearance in successive stages while keeping the fused surface geometry fixed during appearance refinement.
Finally, we introduce SNAP4D-Bench, a real-world benchmark captured in a multi-view studio that provides reference camera trajectory, reference geometry, and novel views, addressing the shortcomings of existing benchmarks.
We show that our method achieves state-of-the-art geometric accuracy and competitive novel-view rendering quality on both existing benchmarks and ours.
\par\noindent
{\small\urlstyle{same}Project Page: \url{https://vcai.mpi-inf.mpg.de/projects/SNAP4D/}}
\end{abstract}\par}
%
%
\section{Introduction}
\label{sec:intro}
\par
The real world is inherently dynamic.
Objects undergo rigid, non-rigid, or articulated motion, and interactions continuously change the geometry and appearance of the environment.
4D reconstruction aims to maintain an accurate, time-varying representation of this world.
%
Such representations support immersive telepresence \cite{jiang2025reperformer}, mixed reality, robotic perception and interaction in dynamic environments \cite{palazzolo2019bonn}.
In this work, we focus on online dense 4D reconstruction, incrementally building a map from an RGB-D stream.
\par
Building such a 4D reconstruction method is challenging.
For each incoming RGB-D frame, the method must update motion, geometry, and appearance from noisy depth observations under a limited computational budget.
These updates must also account for time-varying correspondences, while self-occlusions, disocclusions, and topological changes complicate maintaining a consistent scene representation.
Moreover, motion, geometry, and appearance are tightly coupled, so errors in one estimate can propagate to the others.


\par
Prior work has made substantial progress on this topic, but \textit{accurate online 4D reconstruction of both appearance and geometry} remains challenging.
Fusion-based methods \cite{newcombe2015dynamicfusion, innmann2016volumedeform, gao18surfelwarp} explicitly model the evolving surface and can recover non-rigid geometry, but provide limited appearance modeling and are typically object-centric, with less emphasis on recovering the entire scene.
%
In contrast, recent Gaussian-based 4D SLAM methods \cite{matsuki20254dtam, Li20254dgsslam, wang2026flow4dgs} offer expressive appearance representations and high-quality scene rendering, but such photometric fidelity does not necessarily translate into accurate and temporally consistent surface geometry \cite{huang20242dgs,liu2025dgmesh}.
Moreover, feed-forward approaches trained on large datasets \cite{zhang2026d4rt, wang2025cut3r, karhade2026any4d}  enable fast reconstruction, but recover mainly point clouds rather than complete dense surface geometry. 
Lastly, offline 4D reconstruction methods \cite{wang2024morpheus, lei2025mosca} achieve high-quality results, but rely on expensive global optimization and cannot operate online.
Altogether, these approaches expose a trade-off between \textit{geometric accuracy}, \textit{appearance quality}, and \textit{online operation}.
To overcome this trade-off, we introduce \textbf{SNAP4D} (\textbf{S}urface a\textbf{N}d \textbf{AP}pearance), an online 4D reconstruction system built around our Gaussian family representation.
Our method maintains a dense set of small, geometrically anchored 2D Gaussians (i.e., \textit{surface-anchored Gaussians}) that are incrementally fused from RGB-D observations to form a persistent surface for non-rigid tracking.
While these surface-anchored Gaussians provide consistent geometry, their constrained placement and small extent limit appearance modeling
To complement them, we introduce a second set of \textit{appearance-residual Gaussians}, each attached to a surface-anchored parent.
These appearance-residual Gaussians inherit their parents' motion while adjusting their local placement, shape, and appearance to fit the observed images.
We refer to each surface-anchored Gaussian and its attached appearance-residual children as a \textit{Gaussian family}.
Our representation thus combines a persistent surface for non-rigid tracking with flexible appearance primitives for high-quality rendering.

Building on this representation, we propose an \textit{online surface-and-appearance (SNAP) update} in which motion is estimated without differentiating through the Gaussian renderer, geometry is incrementally fused from depth observations, and appearance is refined against the observed RGB images while keeping the fused surface geometry fixed. 
To render our Gaussian family representation consistently, we introduce a \textit{family-aware rasterizer} that resolves compositing ambiguities within and across overlapping Gaussian families.

\par
A further challenge is evaluating both geometry and appearance under realistic online reconstruction conditions.
Existing 4D reconstruction benchmarks \cite{matsuki20254dtam, slavcheva2017killingfusion, innmann2016volumedeform, sturm12tumrgbd, palazzolo2019bonn}  do not jointly provide high-fidelity reference geometry, sensor depth from a tracked handheld camera, and independent novel-view observations.
To address this gap, we introduce SNAP4D-Bench, a real-world benchmark for evaluating geometry and novel-view rendering.
Table~\ref{tab:datasets} compares existing benchmarks.

\par
In summary, our contributions are:
\begin{itemize}
    \item We present SNAP4D, an online 4D reconstruction method with a Gaussian family representation, whose surface-anchored parents form a persistent, trackable surface while their appearance-residual children enable expressive appearance modeling.
    \item We propose a family-aware rasterizer for stable compositing of our Gaussian families, together with an online SNAP update that estimates motion, fuses geometry from depth observations, and refines appearance while keeping the surface geometry fixed.
    \item We introduce SNAP4D-Bench, a real-world benchmark for 4D reconstruction that jointly provides per-timestamp reference geometry, handheld RGB-D sequences with tracked camera poses, and independent novel views for evaluating appearance.
\end{itemize}
%
%
\section{Related Work}
\label{sec:related-work}
\par
\textbf{Non-Rigid Reconstruction and 4D SLAM}.
DynamicFusion \cite{newcombe2015dynamicfusion} pioneered online non-rigid reconstruction using volumetric fusion and deformation graphs, with subsequent works improving correspondence-based tracking \cite{innmann2016volumedeform}, correspondence-free volumetric alignment \cite{slavcheva2017killingfusion, slavcheva2018sobolevfusion}, and motion estimation through structured priors or learned correspondences \cite{li2018articulatedfusion, bozic2020deepdeform, bozic2020neural, lin2022occlusionfusion}.
SurfelWarp \cite{gao18surfelwarp} instead uses surfels for efficient fusion and deformation updates.
Overall, this line of work primarily targets accurate non-rigid geometry and motion, often in object-centric settings, while providing comparatively limited appearance modeling.
Our method builds on SurfelWarp’s explicit geometry while using Gaussian Splatting for expressive appearance modeling.
\par
More recently, 4D SLAM methods adopted 3DGS \cite{kerbl20233dgs} and 2DGS \cite{huang20242dgs} map representations. 
4DTAM \cite{matsuki20254dtam} and 4DGS-SLAM \cite{Li20254dgsslam} model non-rigid motion using Gaussian representations coupled with learned deformation fields. 
D4DGS-SLAM \cite{sun2025d4dgsslam} leverages learned point tracks for dynamics-aware tracking, while DynaGSLAM \cite{li2026dynagslam}, ProDyG \cite{chen2025prodyg}, and Flow4DGS-SLAM \cite{wang2026flow4dgs} exploit combinations of optical flow, segmentation, and point trajectories to improve dynamic Gaussian updates.
Despite their differences, these Gaussian-based approaches primarily optimize their maps through rendering objectives.
In contrast, we maintain a geometrically anchored map following earlier fusion-based methods to improve geometric fidelity.
\par

%
\noindent \textbf{Offline 4D Reconstruction.}
Early offline approaches often recovered temporally coherent non-rigid surfaces by tracking and deforming predefined mesh templates from synchronized multi-view videos \cite{vlasic2008articulated,de2008performance}.
Moving beyond such template-based capture, neural radiance fields \cite{mildenhall2020nerf} enabled more flexible representation of dynamic scenes, and subsequent works modeled time-varying geometry and appearance for novel-view synthesis based on them \cite{pumarola2020dnerf, park2021nerfies, tretschk2021nonrigid}.
More recently, Gaussian-based approaches have enabled efficient dynamic reconstruction from densely captured multi-view videos \cite{luiten2024dynamic, jiang2025reperformer, jiang2025taogs, jiang2024robust}, and from monocular videos \cite{stearns2024marbles, lei2025mosca, kratimenos2024dynmf, lu2024GaGS, yang2024deformable}.
Among these approaches, DualGS \cite{jiang2024robust} and RePerformer \cite{jiang2025reperformer} disentangle motion-control Gaussians from dense appearance Gaussians for high-fidelity human-centric rendering. 
However, their motion primitives primarily serve as deformation controls rather than explicitly representing reconstructed surface geometry, while their appearance Gaussians are attached to these motion controls rather than to an explicit surface.



\par
While the above methods largely emphasize rendering quality, a complementary line of offline work explicitly targets accurate dynamic surface reconstruction. 
Neural implicit approaches include NeuS2 \cite{wang2023neus2} which reconstructs from multi-view cameras, and MorpheuS \cite{wang2024morpheus} reconstructing from monocular RGB-D video.
Recent Gaussian-based methods improve geometric fidelity by coupling Gaussians with explicit meshes \cite{liu2025dgmesh, ma2025mags, zheng2025gaustar}, using surface-oriented Gaussian primitives \cite{chen2025atgs}, combining Gaussian representations with neural surfaces \cite{li2025dgns}, or from sparse multi-view images \cite{wu20264dsurf}.
Unlike these approaches, which rely on complete-sequence optimization or multi-view capture, our method incrementally reconstructs a dynamic map online.

%
\par
\noindent \textbf{Feed-Forward 4D Reconstruction and Correspondence Estimation.}
Feed-forward 3D foundation models such as DUSt3R \cite{wang2024dust3r} and VGGT \cite{wang2025vggt} predict scene structure directly from image collections without per-scene optimization. 
Their 4D extensions \cite{wang2025cut3r,karhade2026any4d,zhang2026d4rt,hu2026vggt4d, st4rtrack2025} adapt this paradigm to dynamic scenes by predicting dynamic point clouds through large-scale correspondence learning.
While these approaches enable fast reconstruction, they predominantly recover point clouds rather than maintaining a persistent surface map.
\par
While feed-forward models learn correspondences jointly with geometry, a large body of work focuses solely on correspondence estimation. 
Sparse keypoint detectors and matchers~\cite{detone2018superpoint,lindenberger2023lightglue, lowe2004sift, sarlin20superglue} establish robust matches between image pairs, optical-flow methods~\cite{teed2020raft,wang2024searaft} predict dense per-pixel motion between frames, and point trackers~\cite{karaev2025cotracker3,zhang2026tapip3d} follow points over long temporal windows.
Our method anchors these correspondence cues to an incrementally maintained explicit surface.
\section{Method}
\label{sec:method}
\begin{figure*}[t]
  \centering
  \includegraphics[width=\textwidth]{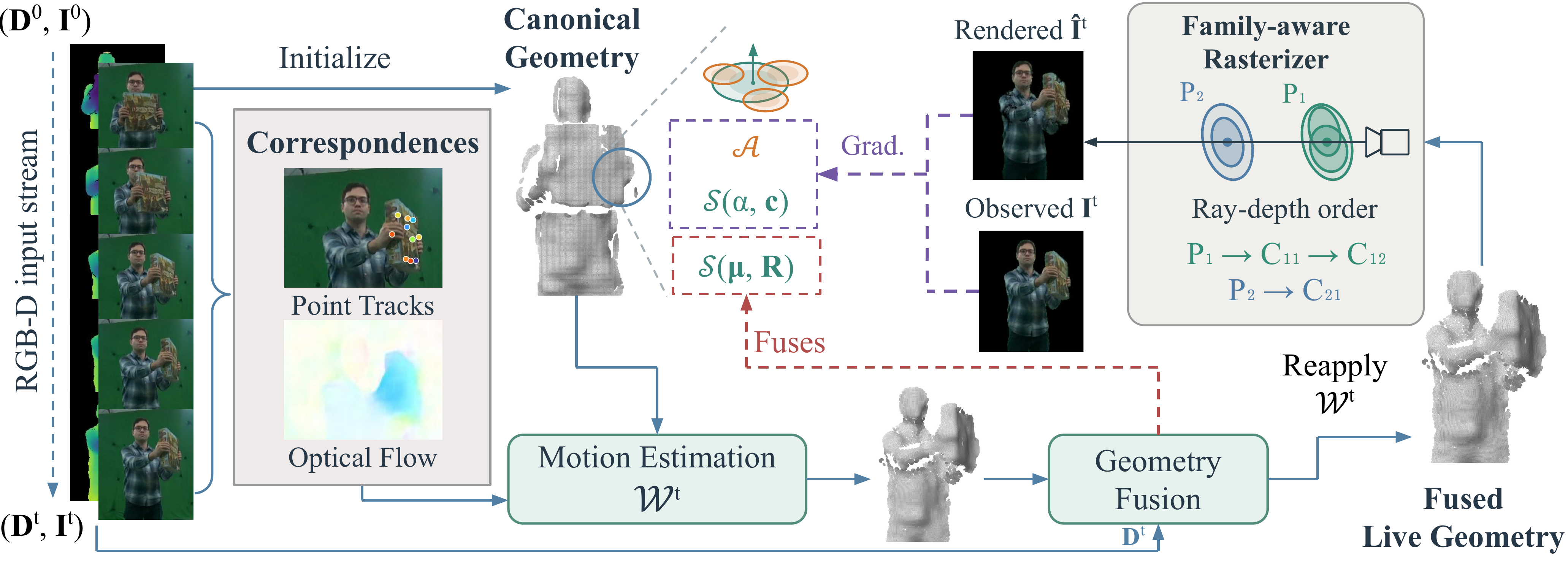}
  \caption{\textbf{Method Overview.}  We estimate surface motion using sparse correspondences initialized with SuperPoint~\cite{detone2018superpoint} and tracked by CoTracker3~\cite{karaev2025cotracker3}, together with dense RAFT optical flow~\cite{teed2020raft}, projective depth constraints, and ARAP regularization. We deform the canonical geometry into the live frame and fuse it with the observed depth. Finally, using our family rasterizer, we optimize the appearance of surface-anchored Gaussians and the parameters of their appearance-residual children against the observed RGB image.
  }
  \label{fig:method-overview}
  \vspace{-7pt}
\end{figure*}


We present SNAP4D, an online approach for 4D reconstruction of geometry and appearance. 
At each time step $t$, we receive an RGB-D frame with a color image $\mathbf{I}^t \in \mathbb{R}^{H\times W\times 3}$ and a depth map $\mathbf{D}^t \in \mathbb{R}^{H\times W}$, with known camera intrinsics $\mathbf{K}$ and a known or estimated camera pose $\mathbf{T}^t \in \mathrm{SE}(3)$. 
We maintain a persistent canonical map of 2D Gaussians that is deformed into the live frame by a deformation graph. 
The map consists of \textit{surface-anchored Gaussians}, which primarily hold geometric information, and \textit{appearance-residual Gaussians}, each attached to a surface-anchored Gaussian parent, which capture additional visual detail (Sec.~\ref{sec:method-representation}). Fig. \ref{fig:method-overview} provides an overview of our online pipeline, which updates motion, geometry, and appearance in successive stages. 
We first review the preliminaries, then describe the Gaussian family representation (Sec.~\ref{sec:method-representation}) and online SNAP update (Sec.~\ref{sec:method-staged-pipeline}).
\subsection{Preliminaries}
\label{sec:preliminaries}
%
\textbf{2D Gaussian Splatting (2DGS):}
We represent the scene with 2D Gaussians ~\cite{huang20242dgs}. 
Each primitive $g=(\boldsymbol{\mu}, \mathbf{R}, \mathbf{s}, \alpha, \mathbf{c})$ is a planar disk with center $\boldsymbol{\mu}\in\mathbb{R}^3$, orientation $\mathbf{R}\in\mathrm{SO}(3)$ whose third column is the surface normal $\mathbf{n}$, scales
$\mathbf{s}\in\mathbb{R}^2$ for each tangent direction, opacity $\alpha$, and color $\mathbf{c} \in \mathbb{R}^3$. 
We omit the higher-order spherical harmonics coefficients for simplicity in our representation. 
For a pixel $\mathbf{x}$, we intersect its camera ray with the plane of primitive $i$ to obtain normalized local coordinates $\mathbf{u}_i(\mathbf{x})\in\mathbb{R}^2$.
The Gaussian weight is then given as
\begin{equation}
    \mathcal{G}_i(\mathbf{x}) =
    \exp\left(-\frac{\|\mathbf{u}_i(\mathbf{x})\|_2^2}{2}\right).
\end{equation}
Sorting the primitives by depth, the pixel color is rendered using differentiable front-to-back $\alpha$-compositing:
\begin{equation}
  C(\mathbf{x}) = \sum_i \mathbf{c}_i\, \alpha_i\, \mathcal{G}_i(\mathbf{x})
  \prod_{j<i}\left(1 - \alpha_j\, \mathcal{G}_j(\mathbf{x})\right).
\end{equation}
In our pipeline, rendered colors guide appearance refinement, while ray-disk intersections provide associations for motion estimation and geometry fusion.
\par
\noindent\textbf{Surfel Fusion: }
Robust online reconstruction incrementally fuses depth observations into a set of surfels~\cite{whelan2015elasticfusion, gao18surfelwarp}, where each surfel carries a confidence $w$ that records how often it has been observed. 
Each new associated online observation $\boldsymbol{\mu}_{\mathrm{obs}}$ updates its position $\boldsymbol{\mu}$ and confidence $w$ as:
\begin{equation}
  \boldsymbol{\mu} \leftarrow \frac{w\boldsymbol{\mu} + \boldsymbol{\mu}_{\mathrm{obs}}}{w+1}, \quad
  w \leftarrow w+1
\label{eq:surfel-fusion}
\end{equation}
The normal can also be updated similarly.
This fusion step incrementally refines the geometry, and we apply the same principle to fuse our surface-anchored Gaussians.
\par
\noindent\textbf{Deformation Graph:}
Prior work on robust non-rigid reconstruction ~\cite{gao18surfelwarp, newcombe2015dynamicfusion, lin2022occlusionfusion} commonly models motion with a deformation graph.
The graph consists of nodes $\mathcal{N}=\{N_m\}_{m=1}^{M}$, each with a canonical position $\mathbf{p}_m\in\mathbb{R}^3$, a time-varying rigid transform parameterized by a rotation $\mathbf{R}_m^t\in \mathrm{SO}(3)$ and translation $\boldsymbol{\tau}_m^t\in\mathbb{R}^3$, and an influence radius $r_m$.
Each node defines a local rigid deformation $\mathcal{W}_m^t(\mathbf{x})=\mathbf{R}_m^t(\mathbf{x}-\mathbf{p}_m)+\mathbf{p}_m+\boldsymbol{\tau}_m^t$.
For a canonical primitive with center $\boldsymbol{\mu}$ and orientation $\mathbf{R}$, let $\mathrm{knn}(\boldsymbol{\mu})$ denote the indices of its $k$ nearest graph nodes.
%
Dual-quaternion blending ~\cite{kavan2007dqb} of the corresponding node transforms gives the primitive’s live position and orientation:
\begin{equation}
    (\boldsymbol{\mu}^t, \mathbf{R}^t)  = \mathrm{DQB}\bigl(\boldsymbol{\mu},\mathbf{R},\{(\omega_m(\boldsymbol{\mu}),\mathcal{W}_m^t)\}_{m\in\mathrm{knn}(\boldsymbol{\mu})}\bigr),
    \label{eq:dqb_blending}
\end{equation}
where $\omega_m(\boldsymbol{\mu})\propto\exp(-\|\boldsymbol{\mu}-\mathbf{p}_m\|_2^2/(2r_m^2))$ are skinning weights normalized over the $k$ selected nodes.
%
\subsection{Gaussian Family Representation}
\label{sec:method-representation}
To achieve accurate reconstruction of both surface geometry and appearance, we introduce a Gaussian family representation comprising two sets of Gaussians ($\mathcal{G}=\mathcal{S}\cup\mathcal{A}$). 
The \textit{surface-anchored} Gaussians $\mathcal{S}$ form a persistent surface for non-rigid tracking and fusion, while the appearance-residual Gaussians $\mathcal{A}$ are attached to \textit{surface-anchored} parents to capture additional visual detail. 
Each surface-anchored Gaussian and its attached appearance-residual children constitute a Gaussian family.
The map is maintained in a \textit{canonical} frame anchored to the first frame and deformed into the live frame at each time $t$ by the deformation graph.
%
\par
\noindent\textbf{Surface-anchored Gaussians ($\mathcal{S}$):}
%
Each surface-anchored Gaussian is a 2D Gaussian $g_{\mathcal{S}}=(\boldsymbol{\mu}, \mathbf{n}, s, \alpha, \mathbf{c}, w)$, augmented with a fusion confidence $w$. 
%

%
We initialize each Gaussian's position $\boldsymbol{\mu}$ by
backprojecting depth, its normal $\mathbf{n}$ from the estimated normal map, and its color $\mathbf{c}$ from the RGB image.
%
Following SurfelWarp~\cite{gao18surfelwarp}, we initialize its scale $s$ from the pixel's metric footprint.
%
\par
Importantly, to maintain stable surface geometry, we constrain surface-anchored Gaussians to their attached surface with the initialized small extent.
However, these restrictions limit their flexibility for detailed appearance modeling.
We therefore introduce appearance-residual Gaussians to better capture appearance details, as discussed next.

\par
\noindent\textbf{Appearance-residual Gaussians ($\mathcal{A}$):}
Each appearance-residual Gaussian $g_{\mathcal{A}}$ is attached to a surface-anchored parent $g_{\mathcal{S}}$ to model the detailed surface appearance. 
They are defined relative to their parents as
$g_{\mathcal{A}} = (\boldsymbol{\delta},\, \theta,\, \boldsymbol{\rho},\, \mathbf{c},\, \alpha)$,
where $\boldsymbol{\delta} = (\delta_u, \delta_v, 0)$  is an in-plane offset that allows the child to slide along the parent's disk only,
$\theta \in \mathbb{R}$ is an in-plane rotation about the parent normal, $\boldsymbol{\rho} \in \mathbb{R}^2$ is multiplicative anisotropic scaling relative to the parent, and $\mathbf{c}$ and $\alpha$ are its own color and opacity.
%
%
%
\par
\noindent\textbf{Deformation:}
%
Next, to model deformations and motions, we define a deformation graph over the surface-anchored Gaussians.
%
Deforming a surface-anchored Gaussian with the graph using Eq.~\ref{eq:dqb_blending} gives its live center and orientation $(\boldsymbol{\mu}_{\mathcal{S}}^t, \mathbf{R}_{\mathcal{S}}^t)$, while its scale, opacity, and color remain unchanged. 
On the other hand, appearance-residual Gaussians are not directly skinned to the graph, instead, they inherit their parent's live frame:
\begin{equation}
  \boldsymbol{\mu}_{\mathcal{A}}^t = \boldsymbol{\mu}_{\mathcal{S}}^t + \mathbf{R}_{\mathcal{S}}^t\, \boldsymbol{\delta}
  \qquad
  \mathbf{R}_{\mathcal{A}}^t = \mathbf{R}_{\mathcal{S}}^t\, \mathbf{R}(\theta)
\end{equation}
where $\mathbf{R}(\theta)$ is an in-plane rotation about the parent normal. 
\par
\noindent \textbf{Family-Aware Rasterization:}
While our Gaussian family representation provides flexibility for appearance modeling, it also introduces challenges during rasterization. 
Within a Gaussian family, the appearance-residual Gaussians share their parent's plane and therefore have identical ray-plane intersection depths at a given pixel. 
Moreover, neighboring surface-anchored Gaussians may be located close to each other, and thus represent overlapping regions of the same surface at similar depths.
Together, these issues can lead to ambiguity in both within-family and inter-family compositing order, which has been known to cause strong view-dependent popping artifacts~\cite{radl2024stopthepop}.
To address these challenges and enable realistic appearance rendering, we introduce our \textit{family-aware rasterizer}.
\par
Our family-aware rasterizer addresses within-family ambiguity by compositing the parent first, followed by its children in a stable creation order.
Moreover, for inter-family ordering, we retain up to $B=32$ candidate families per pixel and sort them by their exact ray-plane intersection depths, instead of using standard tile-based sorting.
After sorting, for each pixel  $\mathbf{x}$ we select the nearest front-facing surface-anchored Gaussian $g_\mathcal{S}^*$, whose depth is $d^*$ and normal is $\mathbf{n}^*$, to establish the reference surface for that pixel.
Only Gaussians with depth and normal consistent with this reference are retained for rendering:
\begin{equation}
  \mathcal{V}(\mathbf{x}) = \{\, i : |d_i(\mathbf{x}) - d^\star(\mathbf{x})| < \epsilon_d, \; \mathbf{n}_i^{\top} \mathbf{n}^\star(\mathbf{x}) > \epsilon_n \,\}
  \label{eq:render-gate}
\end{equation}
where  $\epsilon_d$ depth tolerance and  $\epsilon_n$  minimum normal agreement to the established surface.
Color is rendered by $\alpha$-compositing over the retained Gaussians $\mathcal{V}(\mathbf{x})$:
\begin{equation}
  C(\mathbf{x}) = \sum_{i\in\mathcal{V}(\mathbf{x})} \mathbf{c}_i\, \alpha_i\, \mathcal{G}_i(\mathbf{x})
  \prod_{\substack{
    j\in\mathcal{V}(\mathbf{x})\\
    j <  i
  }}\left(1 - \alpha_j\, \mathcal{G}_j(\mathbf{x})\right)
  \label{eq:rendering}
\end{equation}
While color rendering uses both Gaussian sets, we compute the expected surface depth and normal using only the surface-anchored Gaussians.
For geometry compositing, we use each Gaussian's spatial falloff $\mathcal{G}_i(\mathbf{x})$ directly, independent of its learned appearance opacity, so that appearance refinement does not affect the geometry rendering weights.
The resulting compositing weights are:
\begin{equation}
  w_i(\mathbf{x}) =
  \mathcal{G}_i(\mathbf{x})
  \prod_{\substack{
    j \in \mathcal{V}(\mathbf{x}) \cap \mathcal{S} \\
    j < i
  }}
  \left(1-\mathcal{G}_j(\mathbf{x})\right).
\end{equation}
The expected depth and normal are:
\begin{equation}
  D(\mathbf{x}) =
  \frac{\sum_i w_i(\mathbf{x})\,d_i(\mathbf{x})}
       {\sum_i w_i(\mathbf{x})},
  \quad
  N(\mathbf{x}) =
  \frac{\sum_i w_i(\mathbf{x})\,\mathbf{n}_i}
       {\sum_i w_i(\mathbf{x})},
\end{equation}
where both sums run over the retained surface-anchored Gaussians
$i \in \mathcal{V}(\mathbf{x}) \cap \mathcal{S}$.

\par
\subsection{Online Surface-and-Appearance Update}
\label{sec:method-staged-pipeline}
Our online SNAP update proceeds in three stages: motion estimation, geometry fusion, and appearance refinement.
\par
\noindent\textbf{Motion Estimation:}
Given the live image $\mathbf{I}^t$ and live depth $\mathbf{D}^t$, we first optimize the deformation-graph transforms $\mathcal{W}^t$, using projective depth, optical flow, and sparse keypoint correspondences together with as-rigid-as-possible (ARAP)~\cite{sorkine2007arap} prior.
\par
Following previous work~\cite{innmann2016volumedeform,
gao18surfelwarp,newcombe2015dynamicfusion}, we use projective
depth constraints to align the deformed surface with the
live depth observation $\mathbf{D}^t$.
For each pixel with valid depth, we retrieve the
surface-anchored Gaussians intersecting the depth ray.
We back-project the observed depth to a 3D point and associate
it with these ray-disk intersections, rejecting pairs with
excessive 3D distance or inconsistent normals.
Each accepted pair provides a displacement from the
intersection to the observed point.
We average these displacements per Gaussian and add the
result to its current deformed center to obtain a target
center $\mathbf{q}_i^t$.
Using the normalized average of its associated observed
normals, $\mathbf{n}_i^t$, we minimize the point-to-plane loss:
\begin{equation}
  \mathcal{L}_{\mathrm{depth}}
  =
  \frac{1}{|\mathcal{A}_{\mathrm{depth}}^t|}
  \sum_{i \in \mathcal{A}_{\mathrm{depth}}^t}
  \left[
    (\mathbf{n}_i^t)^\top
    (\boldsymbol{\mu}_i^t-\mathbf{q}_i^t)
  \right]^2,
\end{equation}
where $\mathcal{A}_{\mathrm{depth}}^t$ denotes the set of associated
surface-anchored Gaussians.
\par
To handle larger motions, we additionally use dense optical-flow correspondences estimated by RAFT~\cite{teed2020raft} between consecutive images $\mathbf{I}^{t-1}$ and $\mathbf{I}^t$.
In the source view, we associate pixels with surface-anchored Gaussians near the frontmost surface layer, retaining only associations whose ray-disk intersections are consistent with the observed depth and normals.
We follow these pixels into the current frame using the estimated flow, rejecting matches that fail forward-backward consistency or have invalid target depth. 
The remaining target pixels are back-projected to 3D. 
As with the projective depth term, we aggregate the resulting displacement corrections per Gaussian to obtain a target center $\hat{\boldsymbol{\mu}}_i^t$.
We then minimize the point-to-point loss:
\begin{equation}
  \mathcal{L}_{\mathrm{flow}}
  =
  \frac{1}{|\mathcal{A}_{\mathrm{flow}}^t|}
  \sum_{i \in \mathcal{A}_{\mathrm{flow}}^t}
  \left\|
    \boldsymbol{\mu}_i^t-\hat{\boldsymbol{\mu}}_i^t
  \right\|_2^2,
\end{equation}
where $\mathcal{A}_{\mathrm{flow}}^t$ denotes the set of surface-anchored Gaussians with accepted flow associations.
\par
To reduce accumulated drift from frame-to-frame optical flow, we additionally establish longer-term correspondences using point tracks.
We detect SuperPoint keypoints~\cite{detone2018superpoint} in the observed RGB images, associate them with surface-anchored Gaussians, and track their positions over time using CoTracker3~\cite{karaev2025cotracker3}. 
At frame $t$, CoTracker predicts an image position $\mathbf{u}_a^t$ and tracking confidence $s_a$ for each tracked feature $a$.
For tracks with valid observed depth, we back-project $\mathbf{u}_a^t$ to obtain a 3D target $\mathbf{q}_a^t$ for the associated Gaussian, forming the set $\mathcal{A}_{\mathrm{3D}}^t$.
We then minimize the point-to-point loss:
\vspace{-8pt}
\begin{equation}
  \mathcal{L}_{\mathrm{track}}
  =
  \frac{1}{|\mathcal{A}_{\mathrm{3D}}^t|}
  \sum_{a \in \mathcal{A}_{\mathrm{3D}}^t}
  \left\|
    \boldsymbol{\mu}_a^t-\mathbf{q}_a^t
  \right\|_2^2.
\end{equation}
Every ten frames, we detect SuperPoint keypoints and initialize new tracks on previously untracked surface-anchored Gaussians that have persisted for at least ten frames.
\par
%
Finally, we regularize the deformation graph transforms with an ARAP term~\cite{sorkine2007arap}, where each node's rigid transform should predict its neighbors' live positions. 
%
%
Specifically, with the live node position $\mathbf{p}_m^t = \mathbf{p}_m + \boldsymbol{\tau}_m^t$, we define the loss over graph edges $\mathcal{E}$ as:
\begin{equation}
\mathcal{L}_{\mathrm{arap}}
=
\frac{1}{|\mathcal{E}|}
\sum_{(m,n)\in\mathcal{E}}
\|
\mathbf{R}_m^t\,(\mathbf{p}_n - \mathbf{p}_m) - (\mathbf{p}_n^t - \mathbf{p}_m^t)\|_2^2
\end{equation}
%
We optimize these losses jointly, weighted by $\lambda_{\mathrm{depth}}$, $\lambda_{\mathrm{flow}}$, $\lambda_{\mathrm{track}}$ and $\lambda_{\mathrm{arap}}$, using a damped Gauss-Newton solver.
%
%
\par
%
\noindent\textbf{Geometry Fusion:}
%
With the deformation fixed, we compare the warped surface against the observed depth and use any remaining disagreement to propose new geometry (i.e., a new depth and normal).
We then fuse this geometry into the surface-anchored Gaussians using Eq. \ref{eq:surfel-fusion}.
In this way, fusion accumulates evidence from repeated observations of the same surface, allowing the reconstructed geometry to stabilize over time.
\par
%
\noindent\textbf{Appearance Refinement:}
Together, the motion and geometry stages determine the live
geometry of the surface-anchored Gaussians.
We hold this geometry fixed during appearance optimization while refining the parents' colors and opacities and all the parameters of their appearance-residual children.
We minimize a standard $L_1$ photometric loss between the rendered image $\hat{\mathbf{I}}^t$ (with Eq. \ref{eq:rendering}) and the observed image $\mathbf{I}^t$, together with an isotropy regularization used in previous works \cite{matsuki20254dtam, wang2026flow4dgs} that discourages elongated child footprints:
\vspace{-5pt}
\begin{equation}
  \mathcal{L}_{\mathrm{rend}}
  =
  \mathcal{L}_1 + \lambda_{\mathrm{iso}} \mathcal{L}_{\mathrm{iso}},
\end{equation}
\vspace{-5pt}
which we optimize using Adam \cite{kingma2014adam}.

\section{SNAP4D-Benchmark}
\label{sec:dataset}
Quantitative evaluation of non-rigid 4D reconstruction is challenging as it requires reference information for camera motion, time-varying surface geometry, and appearance from novel viewpoints. 
However, these references are rarely available together for real-world handheld RGB-D captures. 
As summarized in Tab.~\ref{tab:datasets}, existing benchmarks typically support only a subset of these evaluation objectives. 
Conventional non-rigid reconstruction datasets \cite{innmann2016volumedeform,slavcheva2017killingfusion} provide few of the required evaluation information, and therefore primarily support qualitative inspection.
\begin{table}[h]
\centering
\small
\caption{Comparison of datasets that use RGB-D camera for evaluating 4D non-rigid reconstruction.
Our benchmark is the only real-world dataset that jointly provides a moving RGB-D sensor with reference camera trajectory, reference geometry, and NVS targets from multiple viewpoints. 
$^\dagger$Synthetic dataset.
}
\label{tab:datasets}
\setlength{\tabcolsep}{2.5pt}
\begin{tabular}{lcccc}
\toprule
Dataset & \makecell{Depth\\Sensor} & \makecell{Reference\\Trajectory}
        & \makecell{Reference\\Geometry} & \makecell{NVS\\Views} \\
\midrule
VolumeDeform~\cite{innmann2016volumedeform}& $\checkmark$     & $\times$ & $\times$ &  $\times$ \\
KillingFusion~\cite{slavcheva2017killingfusion} & $\checkmark$ & Static & $\times$ &  $\times$ \\
MIT~\cite{vlasic2008articulated} & $\times$ & Static & $\checkmark$ &  $\checkmark$ \\
TUM RGB-D~\cite{sturm12tumrgbd} & $\checkmark$ & $\checkmark$ & $\times$ &  $\times$ \\
Bonn~\cite{palazzolo2019bonn} & $\checkmark$ & $\checkmark$ & Static only  &  $\times$ \\
iPhone~\cite{gao2022monocular} & $\checkmark$ & $\checkmark$ & $\times$ &  $\checkmark$ \\
Sim4D$^\dagger$~\cite{matsuki20254dtam} & $\times$ & $\checkmark$ & $\checkmark$ &  $\checkmark$ \\
\midrule
\textbf{SNAP4D-Bench (Ours)} & $\checkmark$     & $\checkmark$ & $\checkmark$ &  $\checkmark$ \\
\bottomrule
\end{tabular}
\vspace{-10pt}
\end{table}

Dynamic RGB-D SLAM benchmarks \cite{sturm12tumrgbd,palazzolo2019bonn} provide reference camera trajectories but lack time-varying reference geometry and novel-view observations. 
Conversely, multi-view performance-capture datasets, such as \cite{vlasic2008articulated}, provide synchronized views and reconstructed geometry but do not include a moving handheld RGB-D sensor. 
Dynamic NVS datasets, such as the iPhone dataset \cite{gao2022monocular}, provide held-out viewpoints but no reference surface geometry. 
Finally, Sim4D \cite{matsuki20254dtam} provides exact geometry and camera-pose ground truth, but only for synthetic scenes, which do not capture the complexities of real-world sensor observations.
To address these limitations, we introduce SNAP4D-Bench, a real-world benchmark designed for joint evaluation of geometric reconstruction and novel-view rendering. 
Our benchmark provides handheld RGB-D sequences together with reference camera trajectories, time-varying surface geometry, and synchronized novel-view observations from studio cameras. 
%

\subsection{Data Acquisition}
\label{sec:acquisition}
%
\begingroup
\newcommand{\acqlab}[1]{\node[anchor=north west, font=\bfseries\scriptsize,
    text=white, fill=black, fill opacity=0.58, text opacity=1, inner sep=1.3pt]
    at ([shift={(1.2pt,-1.2pt)}]im.north west) {#1};}
\newcommand{\panelW}[3]{\begin{tikzpicture}\node[inner sep=0](im){\includegraphics[width=#1]{#2}};\acqlab{#3}\end{tikzpicture}}
\newcommand{\panelH}[3]{\begin{tikzpicture}\node[inner sep=0](im){\includegraphics[height=#1]{#2}};\acqlab{#3}\end{tikzpicture}}
\newcommand{\acqrowh}{0.232\linewidth}
\begin{figure}[t]
  \centering
  \panelW{\linewidth}{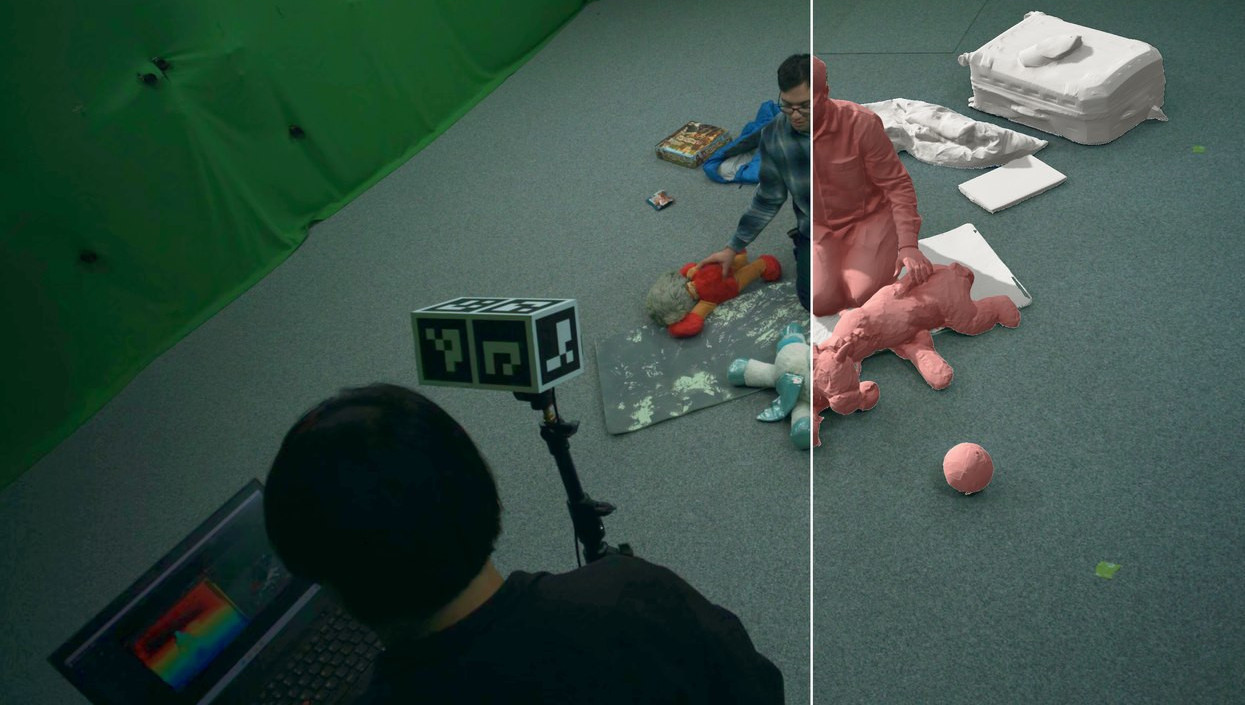}{(a)}\\[1.6pt]
  \panelH{\acqrowh}{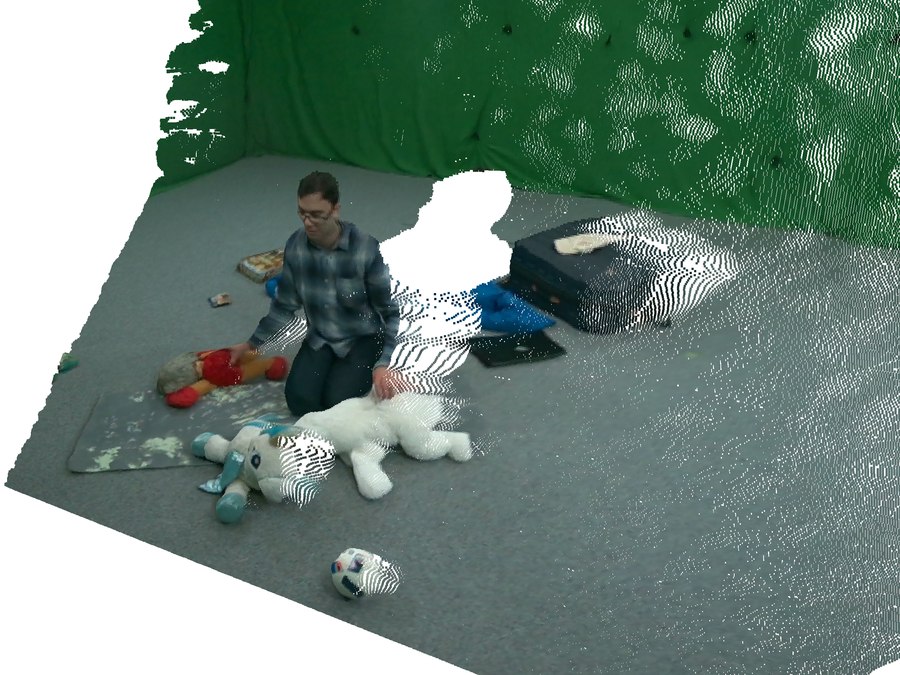}{(b)}\hfill
  \panelH{\acqrowh}{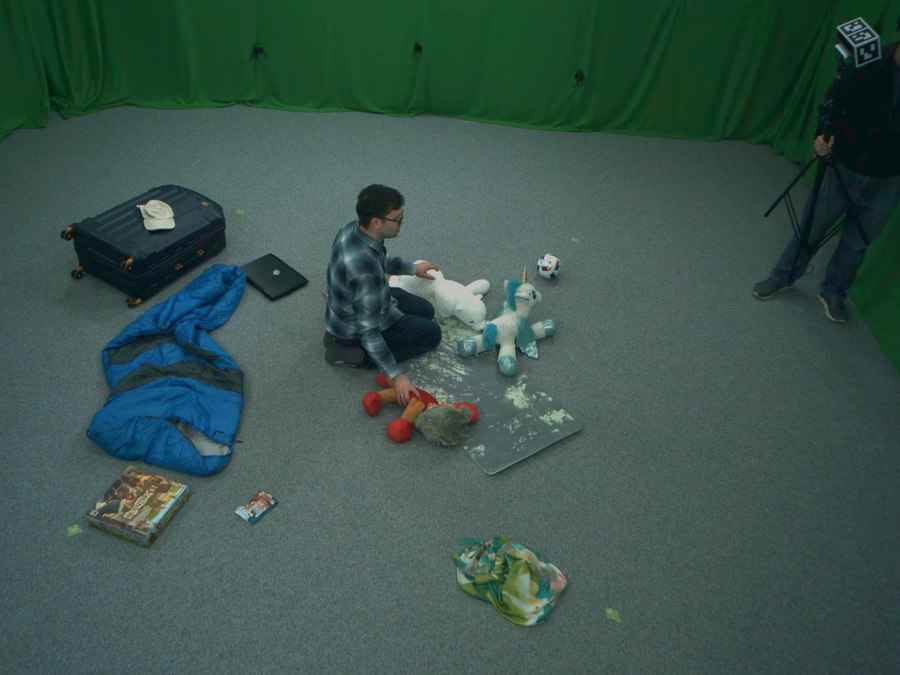}{(c)}\hfill
  \panelH{\acqrowh}{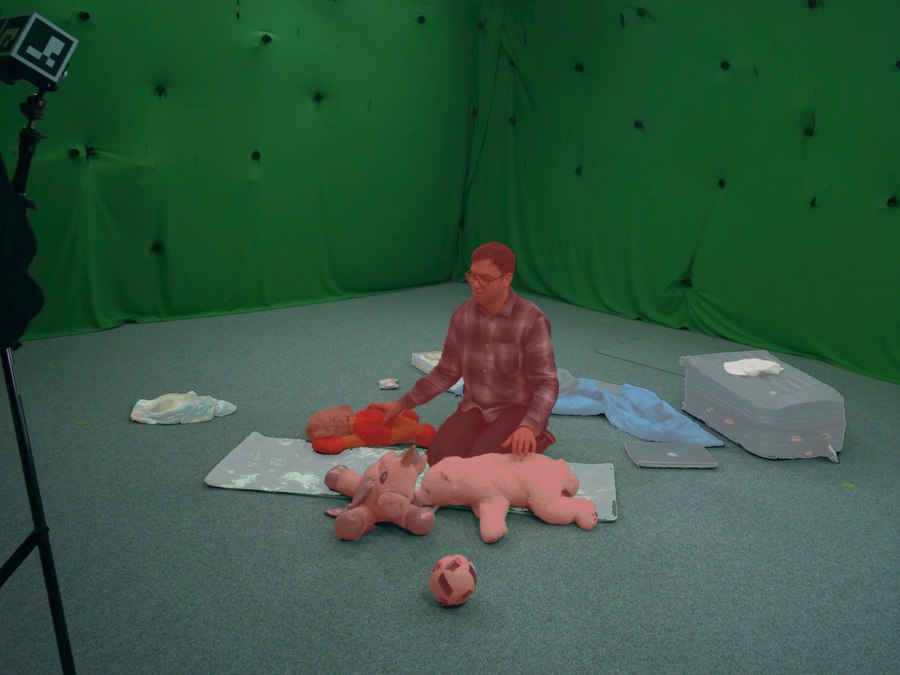}{(d)}
  \caption{\textbf{Data acquisition.}
    \textbf{(a)}~A dynamic scene captured in a calibrated multi-view studio: left highlights the tracked ArUco case, and the right is the reconstructed geometry with ProbeSDF (with labels dynamic/red, static/white).
    \textbf{(b)}~Hand-held D455 RGB-D input backprojected to a colored point cloud.
    \textbf{(c,\,d)}~Two of the calibrated studio views of the same time. 
    \textbf{(d)} overlays the dynamic/static segmentation. }
  \label{fig:data-acquisition}
  \vspace{-10pt}
\end{figure}
\endgroup

\par
Fig.~\ref{fig:data-acquisition} illustrates our acquisition setup and processing pipeline. 
We recorded all sequences in a multi-view studio equipped with 118 calibrated cameras arranged around the capture volume.
A handheld RealSense D455 provides the RGB-D stream used as input. 
To recover its trajectory, we mount the D455 inside a custom enclosure covered with ArUco markers \cite{garrido2014aruco}, following a design inspired by \cite{boscolo2025frame}. 
By detecting these markers in the synchronized studio images, we estimate the handheld camera's pose in the studio coordinate system at every timestamp. 
The RGB-D and studio recordings are temporally aligned using a recorded light flash.
\par
To obtain time-varying reference geometry, we apply ProbeSDF~\cite{toussaint2025probesdf} to the studio images at one-second intervals, which optimizes a neural implicit surface. 
We first obtain foreground masks through background subtraction using an empty-studio capture. 
This allows the reconstructed geometry to include all objects introduced into the scene, including the dynamic subjects, static objects, the operator, and the handheld camera. 
We further annotate 3D bounding boxes to enclose the regions of interest, resulting in dynamic and static foreground.
\par
The studio cameras also provide novel-view observations for appearance evaluation. 
To reduce photometric differences between the handheld and studio cameras, we color-calibrate their images using a ColorChecker chart. 
Since studio images may contain the operator and other regions irrelevant to evaluation, we derive evaluation masks by projecting the labeled reference geometry into each target view. 
To mitigate spurious foreground regions near the floor caused by shadows and reconstruction artifacts, we additionally refine the projected masks using SAM 3 \cite{carion2026sam3}. 
Further details on the camera enclosure, marker-based tracking, reference reconstruction, and NVS pipeline are provided in the supplementary material. 
Our dataset includes $10$ diverse sequences, and some of them are shown in Fig. \ref{fig:teaser}.

\section{Experiments}
\label{sec:experiments}
\begin{figure}[t]
  \centering
\begingroup
\setlength{\tabcolsep}{1pt}
\renewcommand{\arraystretch}{0.85}
\edef\vdwidth{\the\dimexpr\linewidth/5-1.6pt\relax}
\newcommand{\vdimage}[1]{\includegraphics[width=\vdwidth]{images/results/VolumeDeform/#1.jpg}}
\newcommand{\vdviews}[1]{\begin{tabular}{@{}c@{}}\vdimage{#1_rgb}\\[-1pt]\vdimage{#1_normal}\end{tabular}}
\newcommand{\vdinput}[3]{\begin{tabular}{@{}c@{}}{\fontsize{7}{8}\selectfont #2}\\[-1pt]{\fontsize{7}{8}\selectfont Frame #3}\\[-1pt]\vdimage{#1/input}\end{tabular}}
\centering
\begin{tabular}{@{}ccccc@{}}
\fontsize{6}{7}\selectfont Input &
\shortstack{\fontsize{6}{7}\selectfont SNAP4D\\\fontsize{6}{7}\selectfont (Ours)} &
\shortstack{\fontsize{6}{7}\selectfont Flow4DGS-\\\fontsize{6}{7}\selectfont SLAM} &
\fontsize{6}{7}\selectfont 4DTAM &
\fontsize{6}{7}\selectfont SurfelWarp \\[3pt]
\vdinput{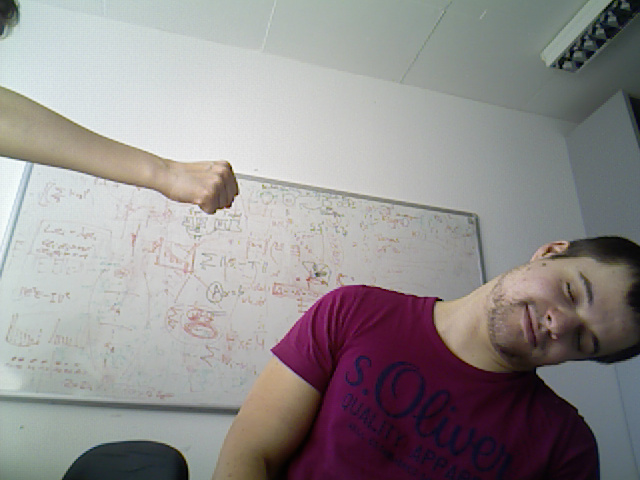}{Boxing}{200} & \vdviews{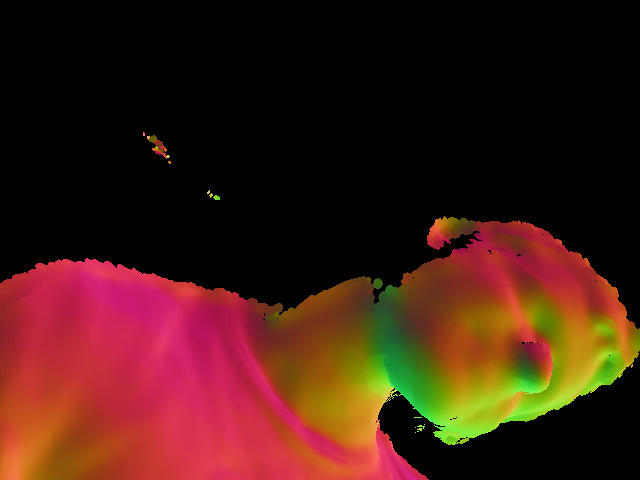} & \vdviews{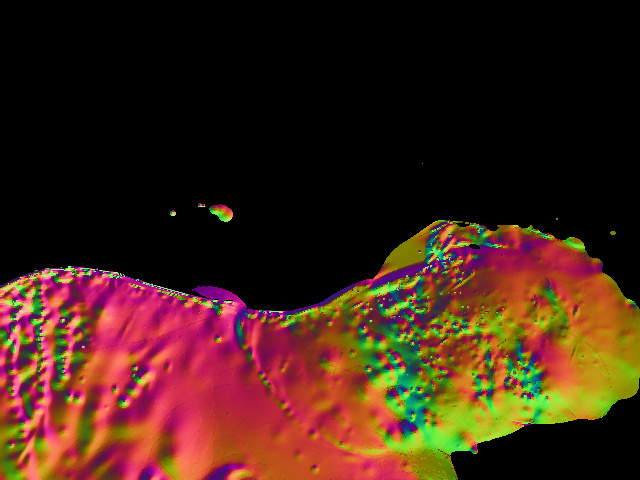} & \vdviews{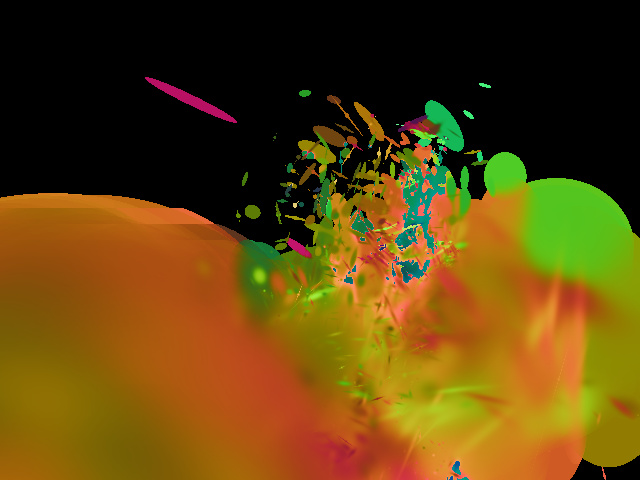} & \vdviews{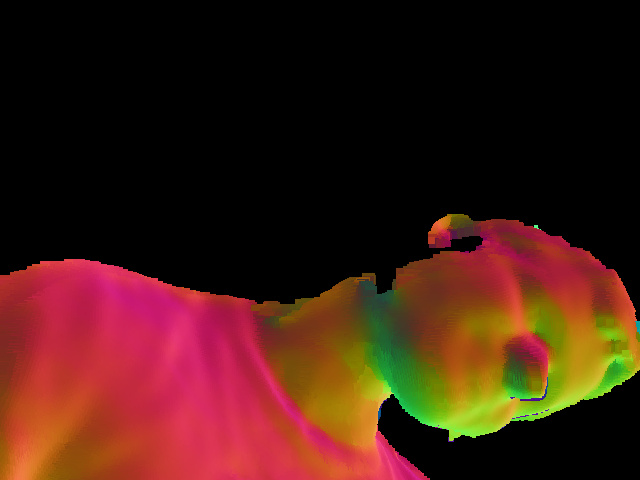} \\[2pt]
\vdinput{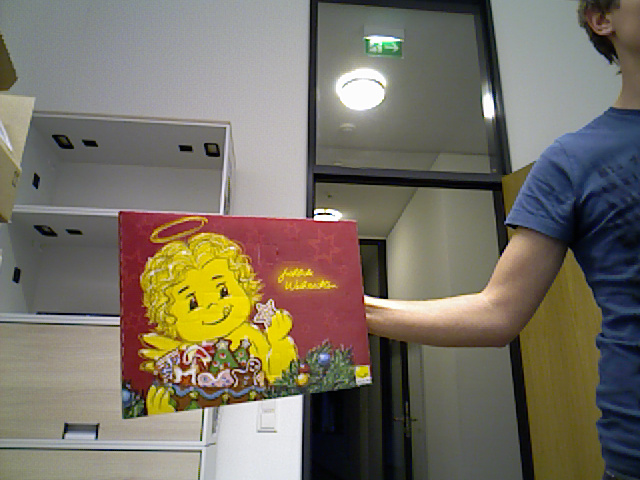}{Calendar}{300} & \vdviews{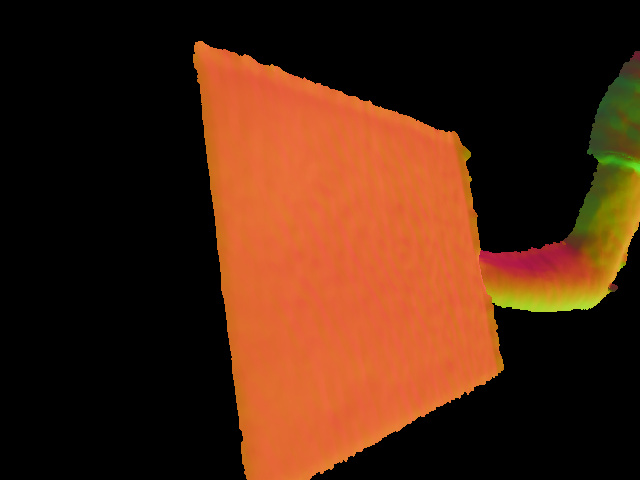} & \vdviews{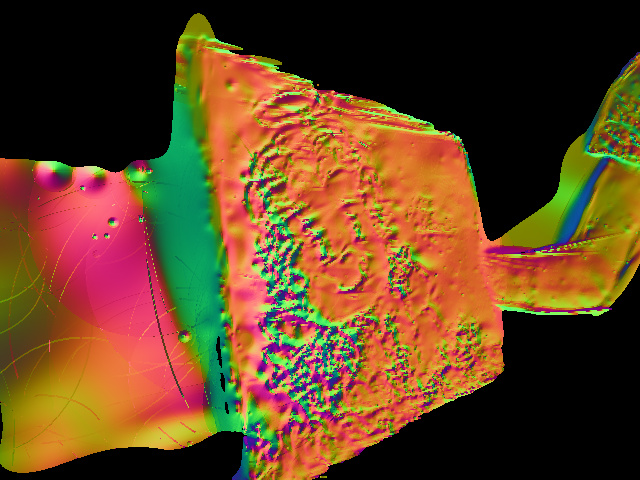} & \vdviews{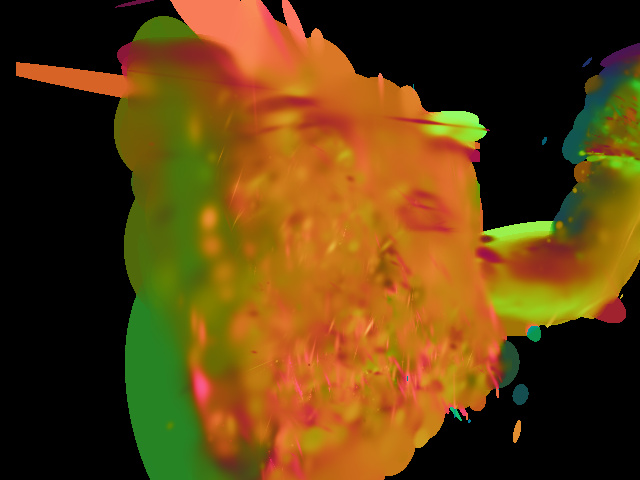} & \vdviews{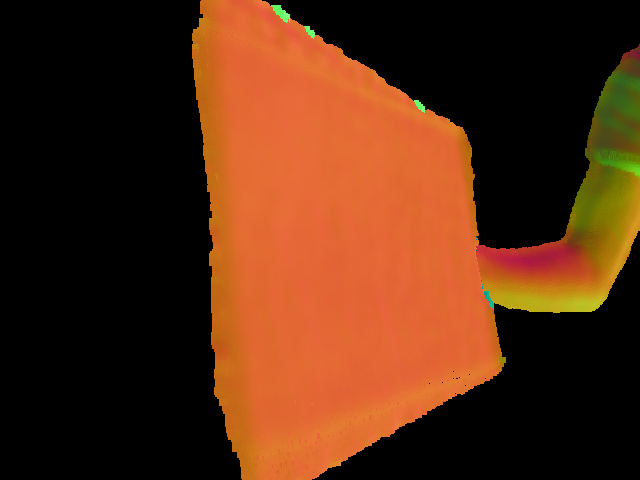} \\[2pt]
\vdinput{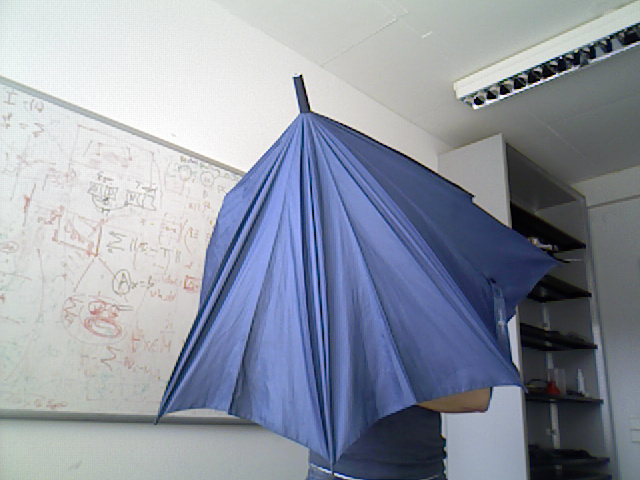}{Umbrella}{475} & \vdviews{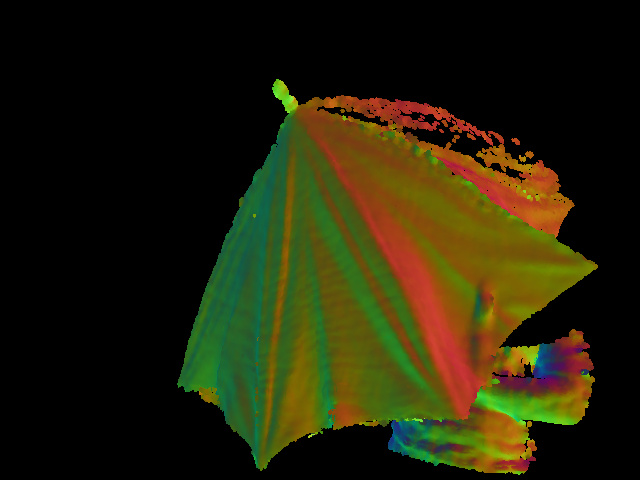} & \vdviews{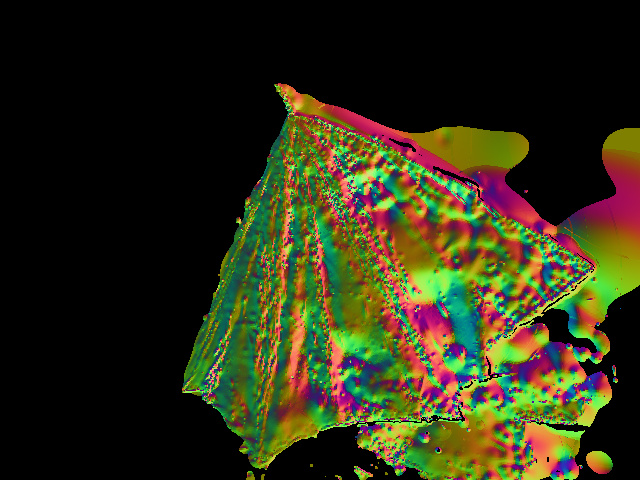} & \vdviews{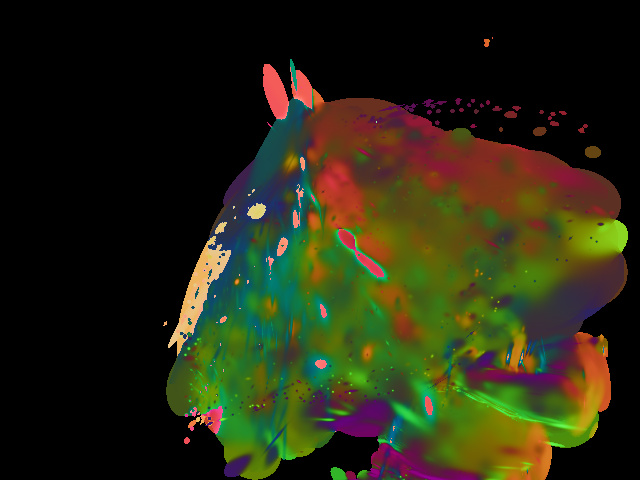} & \vdviews{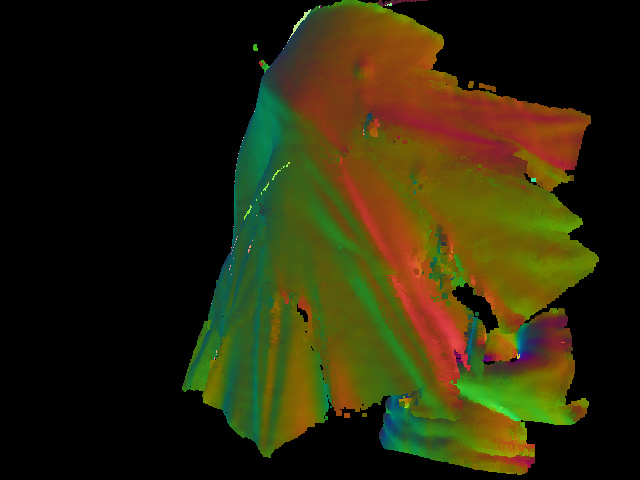} \\[2pt]
\end{tabular}
\endgroup
  \vspace{-5pt}
  \caption{Novel-view comparisons on VolumeDeform. Each scene shows the training RGB image (left), with novel-view RGB and normals rendered from the same novel camera.}
  \label{fig:volume-deform-results}
  \vspace{-10pt}
\end{figure}

\begin{figure}[t]
\centering
\setlength{\tabcolsep}{0pt}
\renewcommand{\arraystretch}{1}
\edef\studiowidth{\the\dimexpr(\linewidth-29pt)/5\relax}
\newcommand{\studioimage}[1]{\includegraphics[width=\studiowidth]{images/results/Studio/#1.jpg}}
\newcommand{\studiopair}[1]{\begin{tabular}{@{}c@{}}\studioimage{#1_rgb}\\ \noalign{\vskip 2pt}\studioimage{#1_normal}\end{tabular}}
\newcommand{\studiochannels}[1]{\begin{tabular}{@{}c@{}}\parbox[c][\dimexpr\studiowidth*#1/500\relax][c]{8pt}{\centering\rotatebox{90}{\fontsize{6}{7}\selectfont RGB}}\\ \noalign{\vskip 2pt}\parbox[c][\dimexpr\studiowidth*#1/500\relax][c]{8pt}{\centering\rotatebox{90}{\fontsize{6}{7}\selectfont Normals}}\end{tabular}}
\newcommand{\studioscene}[3]{%
  \makebox[10pt]{\raisebox{\dimexpr-.5\height+2pt\relax}{\rotatebox{90}{#1}}} &
  \studiochannels{#2} &
  \studiopair{#3/reference} & \studiopair{#3/ours} &
  \studiopair{#3/flow4dgs} & \studiopair{#3/4dtam} & \studiopair{#3/surfelwarp}
  \\ \noalign{\vskip 6pt}
}
\fontsize{7}{8}\selectfont
\begin{tabular}{@{}c@{\hspace{2pt}}c@{\hspace{3pt}}*{4}{c@{\hspace{1.5pt}}}c@{}}
 & & \shortstack{Studio\\reference} & \shortstack{SNAP4D\\(Ours)} & \shortstack{Flow4DGS\\SLAM} & 4DTAM & SurfelWarp \\ \noalign{\vskip 4pt}
\studioscene{Rigid Box (10 s)}{587}{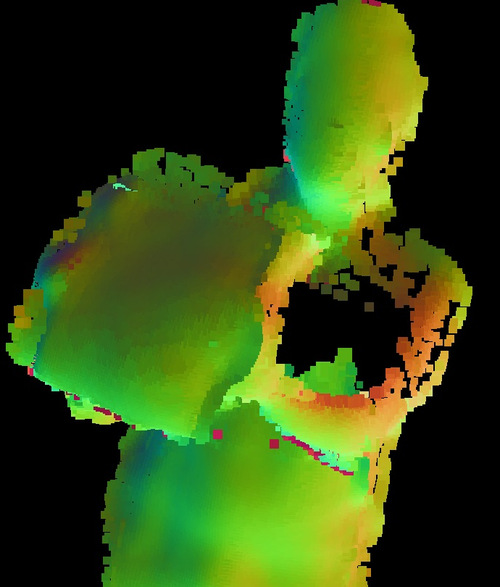}
\studioscene{Old Plush Toy (7 s)}{433}{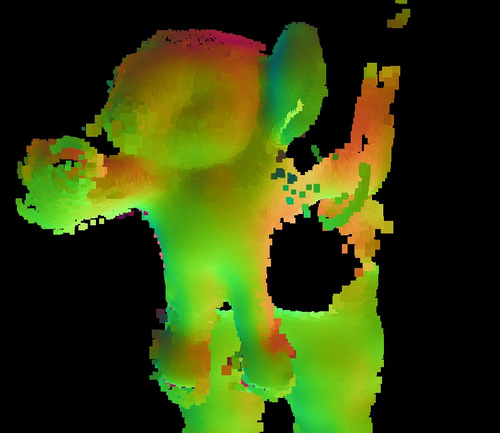}
\studioscene{Nonrigid Fabric (7 s)}{595}{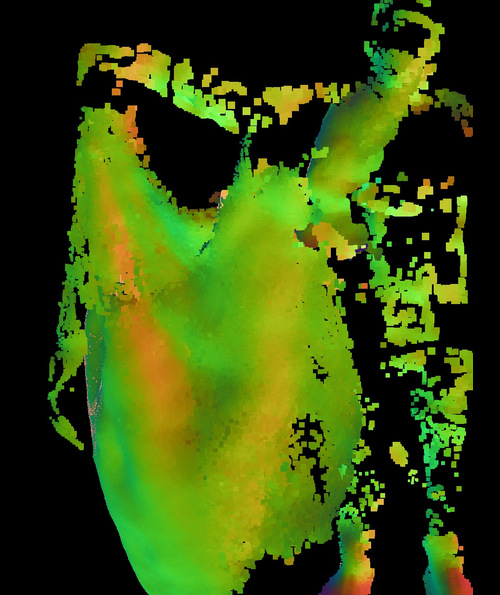}
\studioscene{Arranging Toys (11 s)}{412}{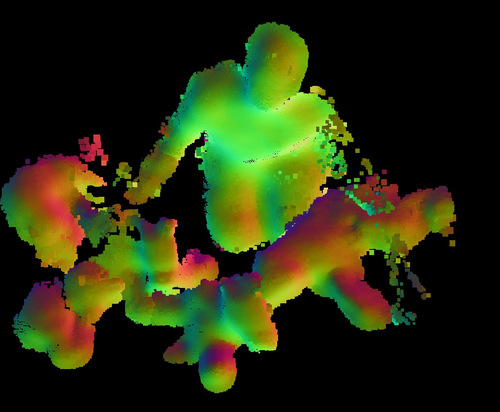}
\end{tabular}
\vspace{-10pt}
\caption{Qualitative novel-view comparisons on SNAP4D-Bench. We show RGB renderings and surface normals from a held-out studio viewpoint together with the studio reference at the given seconds.}
\label{fig:studio-results}
\vspace{-15pt}
\end{figure}

%
In this section, we evaluate SNAP4D against representative non-rigid reconstruction methods in terms of surface reconstruction and novel-view synthesis quality.
\par
\noindent\textbf{Datasets.}
We evaluate on two datasets. 
%
VolumeDeform~\cite{innmann2016volumedeform} provides non-rigid RGB-D sequences, which we use for qualitative comparisons of reconstructed surface normals and novel-view appearance.
Our SNAP4D-Bench (Sec.~\ref{sec:dataset}) contains more challenging dynamic scenes with synchronized multiview observations and reference geometry, enabling quantitative evaluation of both novel-view synthesis and surface accuracy.
\par
\noindent\textbf{Baselines.}
We compare against three dynamic reconstruction methods.
SurfelWarp~\cite{gao18surfelwarp} uses surfel fusion and a deformation graph to model the motion.
Flow4DGS-SLAM~\cite{wang2026flow4dgs} and 4DTAM~\cite{matsuki20254dtam} are dynamic Gaussian Splatting SLAM systems.
Flow4DGS-SLAM models motion using learnable Gaussian offsets and Gaussian mixture models, whereas 4DTAM uses a deformation network.
%
To focus the comparison on non-rigid reconstruction and appearance modeling, we provide all methods with the same camera poses estimated offline.
\par
\noindent\textbf{Metrics.}
We evaluate geometric accuracy and novel-view synthesis on held-out camera views.
For geometry, we report the mean absolute depth error against the rendered reference geometry.
For appearance, we report masked PSNR, SSIM~\cite{wang2004ssim}, and LPIPS~\cite{zhang2018lpips}.
To evaluate reconstruction quality separately from missing or low-confidence predictions, we restrict evaluation to the intersection of the valid dynamic reference mask and each method's valid rendering mask.
For our method, Flow4DGS-SLAM and 4DTAM, we exclude pixels with rendered opacity below 0.5.
For SurfelWarp, we retain surfels that satisfy its native confidence threshold.
%
We average the metrics over the selected novel-view cameras and timestamps.  
This protocol measures appearance and geometric accuracy over the retained regions.

\begin{table}[h]
  \centering
  \caption{Quantitative geometry and novel-view synthesis results on SNAP4D-Bench, averaged over evaluated sequences.}
  \label{tab:snap4d-bench-real}
  \vspace{-6pt}
  \setlength{\tabcolsep}{4pt}
  \resizebox{\columnwidth}{!}{%
  \begin{tabular}{l c ccc}
    \toprule
    & Geometry & \multicolumn{3}{c}{NVS} \\
    \cmidrule(lr){2-2} \cmidrule(lr){3-5}
    Method & Depth L1 (mm)$\downarrow$
           & mPSNR$\uparrow$ & mSSIM$\uparrow$ & mLPIPS$\downarrow$ \\
    \midrule
    SurfelWarp~\cite{gao18surfelwarp}
      & 41.54 & 19.22 & 0.646 & 0.417 \\
    4DTAM~\cite{matsuki20254dtam}
      & 54.48 & 19.31 & \textbf{0.693} & 0.453 \\
    Flow4DGS-SLAM~\cite{wang2026flow4dgs}
      & 89.83 & 17.74 & 0.600 & 0.483 \\
    \midrule
    SNAP4D (Ours)
      & \textbf{30.32} & \textbf{20.73}
      & 0.688 & \textbf{0.290} \\
    \bottomrule
  \end{tabular}
  }
  \vspace{-8pt}
\end{table}

\subsection{Results}

We first present qualitative comparisons on VolumeDeform \cite{innmann2016volumedeform} in Fig.~\ref{fig:volume-deform-results}.
%
%
We observe that Flow4DGS-SLAM produces irregular surface orientations, visible as strong local variations in the normal maps, even in places where its RGB renderings appear plausible.
4DTAM struggles to capture the larger motions in these sequences, reflecting limitations of its deformation representation. 
%
SurfelWarp produces smooth surfaces but suffers from tracking errors in the Calendar and Umbrella sequences, while its novel-view renderings show noticeable appearance distortions.
%
Compared with these baselines, our method preserves more coherent surface geometry and sharper appearance details.
\par
%
We next compare the methods on our SNAP4D-Bench, which is more challenging and exposes limitations of all evaluated approaches.
%
As shown in Fig.~\ref{fig:studio-results}, Flow4DGS-SLAM produces noisy surface normals, while 4DTAM exhibits tracking errors which leads to blurry visual details. 
%
Both SurfelWarp and our method tend to oversmooth the reconstructed surfaces, losing fine geometric detail, while SurfelWarp additionally exhibits blurred and distorted appearance.
Despite these limitations, our method achieves the lowest depth L1 error, highest PSNR, and lowest LPIPS, shown in Tab.~\ref{tab:snap4d-bench-real}, where our method demonstrates better geometric accuracy and appearance quality overall.
We also show free-view 3D rendering results in the Supplementary. 
\subsection{Ablation Studies}
%
We ablate staged optimization, family-aware rasterization, and appearance-residual Gaussians.
As shown in Fig.~\ref{fig:ablations},
optimizing motion and appearance together introduces visible distortions, suggesting photometric optimization can compromise geometric alignment.
Ordinary alpha compositing produces artifacts around the face and hand.
Removing appearance-residual Gaussians leaves gaps due to the limited coverage of surface-anchored primitives.
\par
On the given Rigid Box scene, removing appearance-residual Gaussians increases training-view LPIPS from 0.121 to 0.296.
On novel views, ordinary compositing yields an average LPIPS of 0.385, compared with 0.319 for our family-aware renderer.
The joint optimization increases
depth L1 error from 23.6 to 33.9\,mm.
\par
The ablations in the entire SNAP4D-Bench are in  Tab. \ref{tab:ablations}
\begin{table}[t]
\centering
\caption{Ablation results in SNAP4D-Bench.}
\label{tab:ablations}
\vspace{-5pt}
\small
\setlength{\tabcolsep}{4pt}
\begin{tabular}{lcc}
\toprule
Variant & LPIPS$\downarrow$ & Depth L1 (mm)$\downarrow$ \\
\midrule
Joint motion + app. & \textbf{0.285} & 57.79 \\
Ordinary compositing & 0.360 & 31.15 \\
SNAP4D (Ours) & 0.290 & \textbf{30.32} \\
\bottomrule
\end{tabular}
\vspace{-10pt}
\end{table}

\begin{figure}[h]
\centering
\setlength{\tabcolsep}{2pt}
\fontsize{7}{8}\selectfont
\begin{tabular}{@{}m{7pt}*{5}{>{\centering\arraybackslash}m{0.175\linewidth}}@{}}
\rotatebox{90}{Boxing} &
\includegraphics[width=\linewidth,trim=0 0 160bp 0,clip]{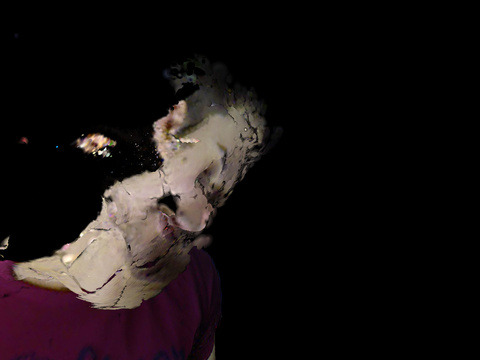} &
\includegraphics[width=\linewidth,trim=0 0 160bp 0,clip]{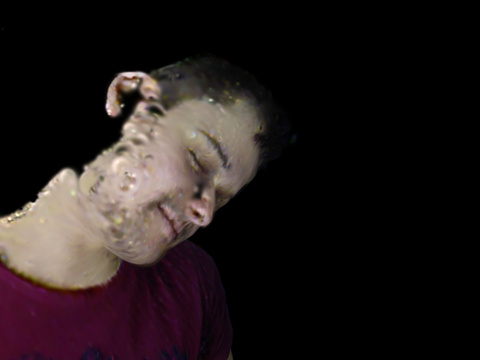} &
\includegraphics[width=\linewidth,trim=0 0 160bp 0,clip]{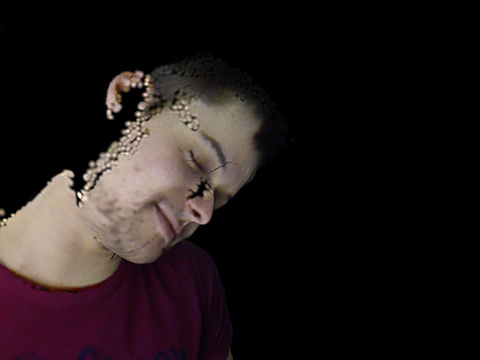} &
\includegraphics[width=\linewidth,trim=0 0 160bp 0,clip]{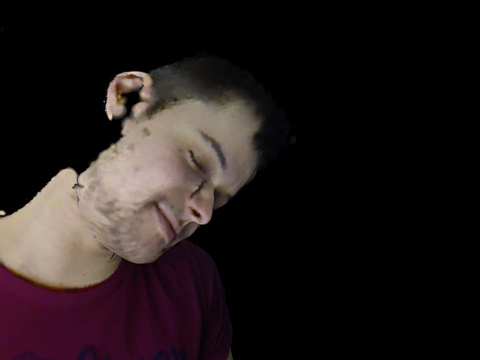} & \\[2pt]
\rotatebox{90}{Rigid Box} &
\includegraphics[width=\linewidth]{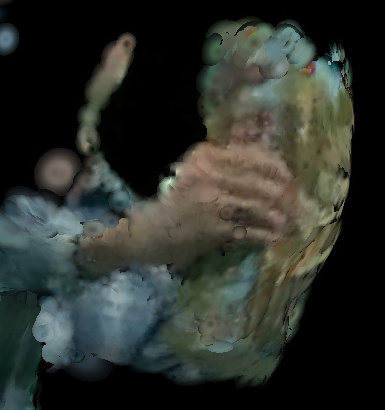} &
\includegraphics[width=\linewidth]{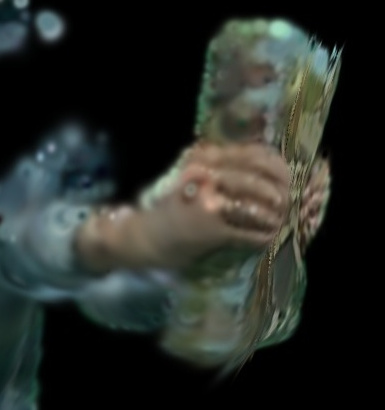} &
\includegraphics[width=\linewidth]{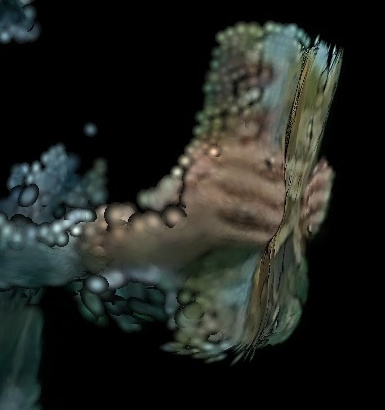} &
\includegraphics[width=\linewidth]{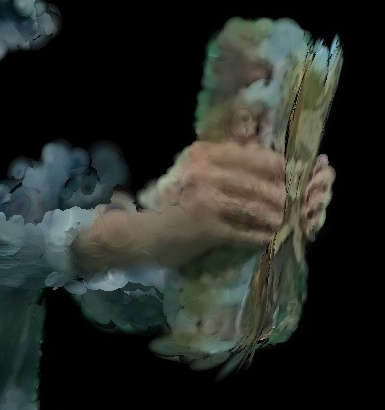} &
\includegraphics[width=\linewidth]{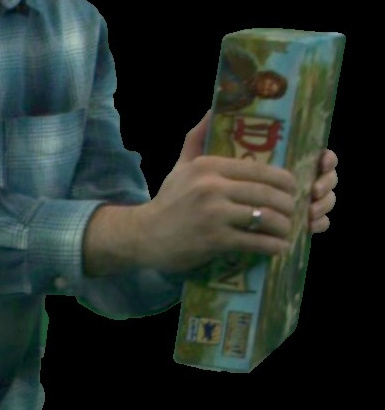} \\
& Joint & Ordinary & Without & SNAP4D & Reference \\
& motion + app. & compositing & children & (Ours) &
\end{tabular}
\vspace{-5pt}
\caption{Qualitative ablations on Boxing and Rigid Box.}
\label{fig:ablations}
\vspace{-15pt}
\end{figure}

\section{Conclusion}

We presented SNAP4D, an online non-rigid RGB-D reconstruction method combining persistent surface geometry with expressive appearance modeling through a Gaussian family representation. 
Our online SNAP update separates motion estimation, geometry fusion, and appearance refinement, while a family-aware rasterizer enables consistent rendering. 
We also introduced SNAP4D-Bench, providing reference camera trajectories, time-varying surface geometry, and novel-view observations. 
Experiments demonstrate improved geometric accuracy and competitive novel-view synthesis quality compared with the evaluated baselines.

\section*{LLM Usage Statement} 
The authors used OpenAI ChatGPT to assist with code implementation of the method and data processing, as well as language editing and improving the clarity of the manuscript. The LLM also supported refinement of the research idea. All AI-assisted code and text suggestions were reviewed and revised by the authors, who remain responsible for the implementation, experimental results, and final manuscript.

{
    \small
    \bibliographystyle{ieeenat_fullname}
    \bibliography{main}
}

\maketitlesupplementary

\section{More Qualitative Results}
\begin{figure}[t]
\centering
\begingroup
\setlength{\tabcolsep}{1pt}
\fontsize{7}{8}\selectfont
\edef\simwidth{\the\dimexpr(\linewidth-24pt)/5\relax}
\newcommand{\simpair}[1]{\begin{tabular}{@{}c@{}}%
\includegraphics[width=\simwidth]{images/results/Sim4D/#1_rgb.jpg}\\[1pt]
\includegraphics[width=\simwidth]{images/results/Sim4D/#1_normals.jpg}\end{tabular}}
\newcommand{\simscene}[2]{%
\raisebox{-.5\height}{\rotatebox{90}{#1}} & \simpair{#2/reference} & \simpair{#2/snap4d} &
\simpair{#2/flow4dgs_slam} & \simpair{#2/4dtam} & \simpair{#2/surfelwarp}\\[4pt]}
\begin{tabular}{@{}c@{\hspace{3pt}}ccccc@{}}
& Reference & \shortstack{SNAP4D\\(Ours)} & \shortstack{Flow4DGS-\\SLAM} & 4DTAM & SurfelWarp \\[3pt]
\simscene{Flag (Frame 210)}{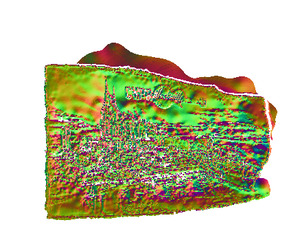}
\simscene{Robot (Frame 470)}{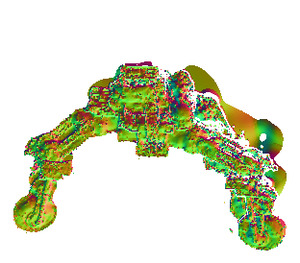}
\simscene{Shoe Rack (Frame 170)}{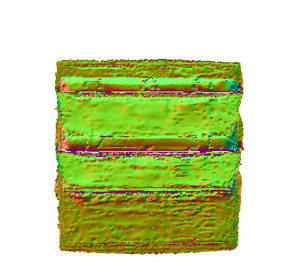}
\end{tabular}
\endgroup
\caption{Qualitative comparisons on synthetic Sim4D dataset from held-out test cameras. Each scene shows RGB renderings (top) and surface normals (bottom) alongside the reference.}
\label{supp:fig:sim4d-results}
\end{figure}

\noindent\textbf{Sim4D.}
We provide additional qualitative comparisons on the synthetic Sim4D dataset~\cite{matsuki20254dtam}.
As shown in Fig.~\ref{supp:fig:sim4d-results}, Flow4DGS-SLAM produces visually plausible RGB renderings, but its surface normals are noisy.
4DTAM yields less noisy normals in these examples, while our reconstructions exhibit smoother surfaces.
SurfelWarp loses track of the object in the Flag and Shoe Rack examples, resulting in distorted geometry and appearance.

\begin{figure}[t]
\centering
\begingroup
\setlength{\tabcolsep}{1pt}
\fontsize{7}{8}\selectfont
\edef\ddwidth{\the\dimexpr(\linewidth-24pt)/5\relax}
\newcommand{\ddpair}[2]{\begin{tabular}{@{}c@{}}%
\includegraphics[width=\ddwidth]{images/results/DeepDeform/#1.jpg}\\[1pt]
\includegraphics[width=\ddwidth]{images/results/DeepDeform/#2.jpg}\end{tabular}}
\newcommand{\ddscene}[2]{%
\raisebox{-.5\height}{\rotatebox{90}{#1}} & \ddpair{#2/input}{#2/input_depth} &
\ddpair{#2/ours_rgb}{#2/ours_normals} & \ddpair{#2/flow4dgs_rgb}{#2/flow4dgs_normals} &
\ddpair{#2/4dtam_rgb}{#2/4dtam_normals} & \ddpair{#2/surfelwarp_rgb}{#2/surfelwarp_normals}\\[4pt]}
\begin{tabular}{@{}c@{\hspace{3pt}}ccccc@{}}
& \shortstack{Input\\RGB-D} & \shortstack{SNAP4D\\(Ours)} & \shortstack{Flow4DGS-\\SLAM} & 4DTAM & SurfelWarp \\[3pt]
\ddscene{002 (Frame 175)}{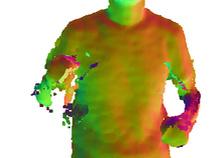}
\ddscene{028 (Frame 75)}{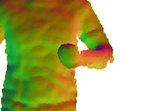}
\end{tabular}
\endgroup
\caption{Qualitative comparisons on DeepDeform. The input column shows training RGB (top) and observed depth (bottom). Method columns show RGB renderings (top) and surface normals (bottom).}
\label{supp:fig:deepdeform-results}
\end{figure}

\noindent\textbf{DeepDeform.}
We also evaluate on real RGB-D sequences from DeepDeform~\cite{bozic2020deepdeform}.
As shown in Fig.~\ref{supp:fig:deepdeform-results}, Flow4DGS-SLAM produces noisy surface normals, while 4DTAM exhibits blurred appearance and distorted hand geometry.
SurfelWarp struggles to maintain alignment around the moving arms, resulting in misplaced surfaces and gaps.
Our method better preserves the arm and hand shapes in these examples.
\par
We refer readers to the supplementary video for novel-view renderings over time.
\section{SNAP4D-Bench Capture and Processing Pipeline}
\label{supp:bench}

\subsection{Benchmark  Overview}
\label{supp:bench-overview}
Our dataset consists of ten curated dynamic scenes, with an average
duration of 10.8 seconds, captured using either a static or a moving RGB-D camera.
The sequences include rigid objects, articulated objects,
nonrigidly deformable materials, human and animal motion.
At one-second intervals, we evaluate novel-view synthesis
from three held-out studio cameras and measure depth L1 error
against reference depth rendered from ProbeSDF reconstructions at the same viewpoints.
An overview of the sequences is provided in the supplementary video.

\subsection{Camera Setup and ArUco Case}
\label{supp:capture}
\begin{figure}[ht]
    \centering
    \resizebox{\linewidth}{!}{%
        \begin{tabular}{@{}c@{\hspace{4pt}}c@{}}
            \includegraphics[height=1.05in]{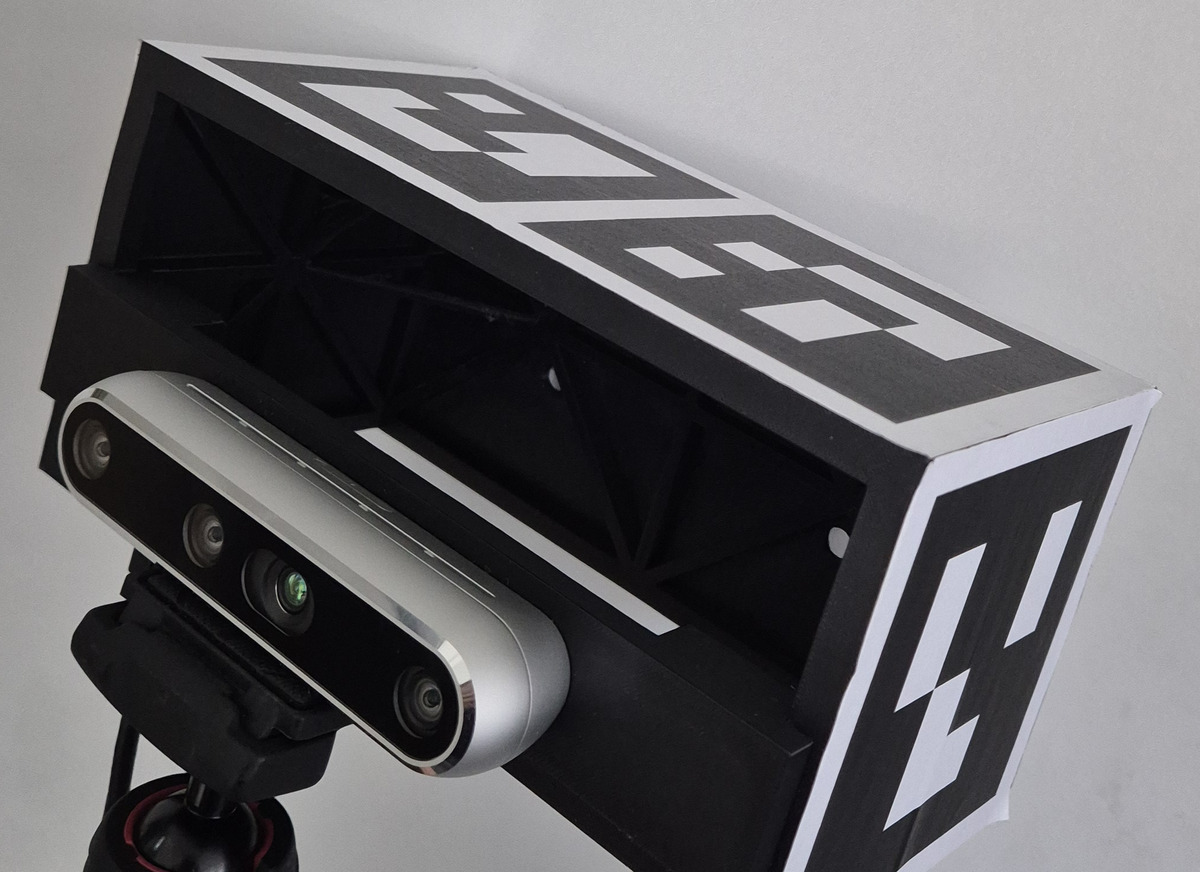} &
            \includegraphics[height=1.35in]{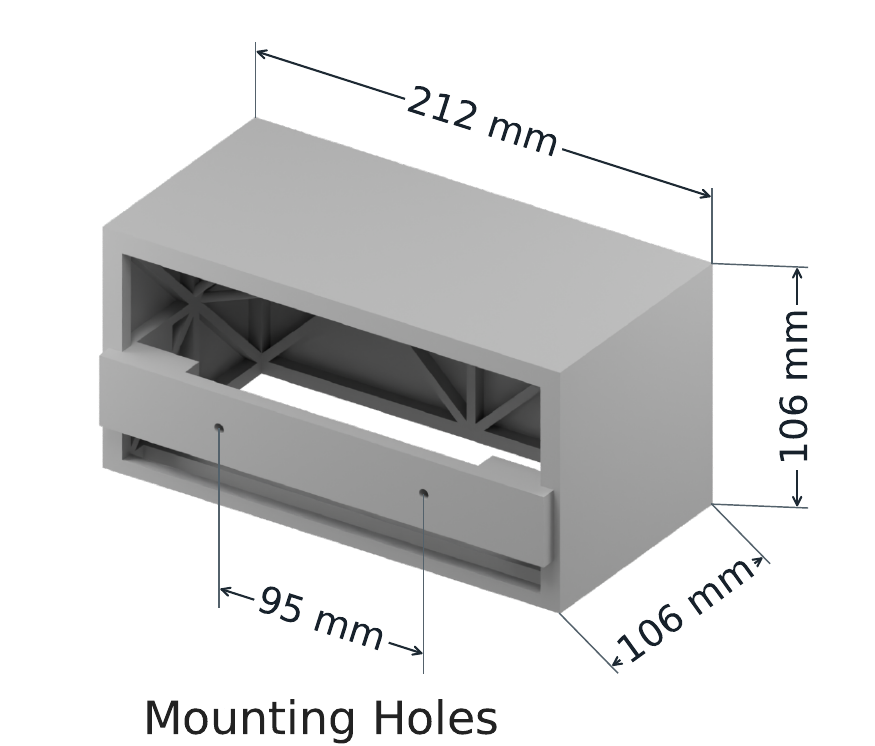} \\[2pt]
            {\small (a) Assembled device} & {\small (b) Case CAD model}
        \end{tabular}%
    }
    \caption{\textbf{D455 marker case.} (a) The RGB-D camera is rigidly
    mounted in a 3D-printed case carrying ArUco markers, enabling the studio cameras to track its pose. (b) The CAD model of the case}
    \label{supp:fig:d455-mount}
\end{figure}

We capture dynamic scenes using a geometrically calibrated array
of studio cameras and an Intel RealSense D455 RGB-D camera.
The studio recordings have a resolution of $4112 \times 3008$
pixels at 25\,fps, while the D455 records both color and depth
at $640 \times 480$ pixels at 60\,fps.
The higher D455 frame rate provides finer temporal sampling when matching observations to studio frames. 
Each studio frame is later paired with its nearest D455 frame
(Sec.~\ref{supp:tracking}), so the released RGB-D sequences follow the
25\,fps studio rate. 
We disable automatic exposure and white balance on both the studio cameras and the D455 color camera to maintain consistent settings for color calibration. 
The D455 infrared emitter is enabled to support depth estimation in weakly textured regions.
\par
The D455 is rigidly mounted in a custom 3D-printed case with dimensions of $212 \times 106 \times 106$\,mm.
Six ArUco markers \cite{garrido2014aruco}, each with a side length of 90\,mm, are
distributed across four faces of the case to support pose estimation from different studio viewpoints and under partial occlusion.
The overview of the attachment is given in Fig.~\ref{supp:fig:d455-mount}. 
This design is adapted from an existing egocentric video capture work \cite{boscolo2025frame} to our setting.

\subsection{Temporal Synchronization}
\label{supp:sync}
The D455 and the studio cameras run on independent clocks.
Studio times follow from the frame index and the fixed 25\,fps rate, while D455 times are taken from the per-frame timestamps recorded by the device. 
To align them, we switch the studio lights off and on at the start and end of each recording, producing brightness transitions visible in both systems.
We localize each transition from the mean image brightness and fit an affine clock model: 
\begin{equation}
 t_{\mathrm{studio}}=a\,(t_{\mathrm{D455}}-t_{\mathrm{ref}})+b
 \label{supp:eq:clock}
\end{equation}
where $a$ compensates for relative clock drift and $b$ is temporal offset, and $t_{\mathrm{ref}}$ is reference D455 timestamp detected at the lights-on event.

\subsection{Camera Tracking}
\label{supp:tracking}
We obtain the pose of the handheld D455 in two steps: the studio cameras
track the ArUco case, and a fixed transformation maps the case to the D455
color camera. 
In the following, we write ${}^{X}T_{Y}$ for the rigid transformation from
frame $Y$ to frame $X$, using the frames $W$ (studio world), $M$ (marker
case), $D$ (D455 color camera), and $B$ (calibration board). 
\par
In each studio frame, we detect the case markers in all studio views and
estimate the case pose by jointly minimizing the reprojection error of the detected marker corners over all observing cameras
\begin{equation}
 {}^{W}T_{M}=\mathop{\arg\min}_{T\in\mathrm{SE}(3)}
 \sum_{i}\sum_{j\in\mathcal V_i}
 \!\left(\left\|\pi_i\!\left({}^{i}T_{W}\,T\,p_j\right)-u_{ij}\right\|_2\right)
 \label{supp:eq:case-pose}
\end{equation}
where $p_j$ are the known marker corners in the case frame $M$,
$\mathcal V_i$ the corners detected in studio camera $i$, $u_{ij}$ their
image positions, $\pi_i$ and ${}^{i}T_{W}$ the calibrated projection and
extrinsics of studio camera $i$.
\par
The case frame and the D455 color-camera frame differ by a fixed rigid
transformation ${}^{M}T_{D}$. We estimate it once from a separate recording in which a calibration board is visible to both the studio cameras and the D455.
At each synchronized time, the board pose in the studio ${}^{W}T_{B}$, its pose in the D455 color camera ${}^{D}T_{B}$, and the tracked case pose ${}^{W}T_{M}$ give
\begin{equation}
 {}^{M}T_{D}=\left({}^{W}T_{M}\right)^{-1}\,{}^{W}T_{B}\,
 \left({}^{D}T_{B}\right)^{-1},
 \label{supp:eq:handeye}
\end{equation}
and we robustly average these estimates over the recording.

\subsection{Color Calibration}
\label{supp:color}
\begin{figure}[t]
    \centering
    \includegraphics[width=\linewidth]{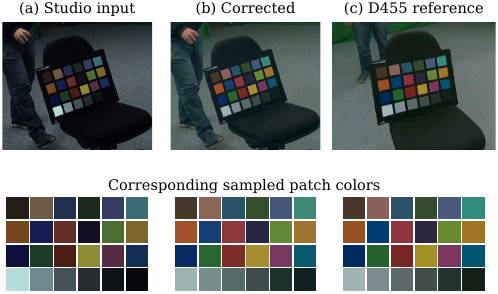}
    \caption{\textbf{Studio to D455 color calibration.}
    We capture a commercial ColorChecker, and map the colors of the studio towards the D455 response. Note that the ColorChecker is at the same physical location in the studio.  }
    \label{supp:fig:color-calibration}
\end{figure}

Methods receive D455 images as input but are evaluated against studio
views, whose color response differs. 
We therefore map each studio camera's colors to the appearance of the D455 color camera.
We record a 24-patch commercial ColorChecker at several stationary placements and orientations throughout the capture volume. 
For each placement, we take the median color of every patch in the D455 image and in each studio view with a clear observation of the chart.
For normalized studio RGB $x\in[0,1]^3$, we fit per camera
\begin{equation}
 \widehat y=\!\left(M x^{\gamma}+o\right)
 \label{supp:eq:color}
\end{equation}
with a scalar exponent $\gamma$, a $3\times3$ matrix
$M$, and an offset $o\in\mathbb{R}^3$, by nonlinear least squares over all
placements.
Figure~\ref{supp:fig:color-calibration} shows an example of the resulting
color alignment with the D455 reference. 
Note that color calibration cannot recover channels that are clipped in the studio images, such as specular highlights. 
These pixels are marked invalid in the released targets and excluded from evaluation. 
\subsection{Geometry Reconstruction and Segmentation}
\label{supp:reconstruction}
\begin{figure}[t]
    \centering
    \includegraphics[width=\linewidth]{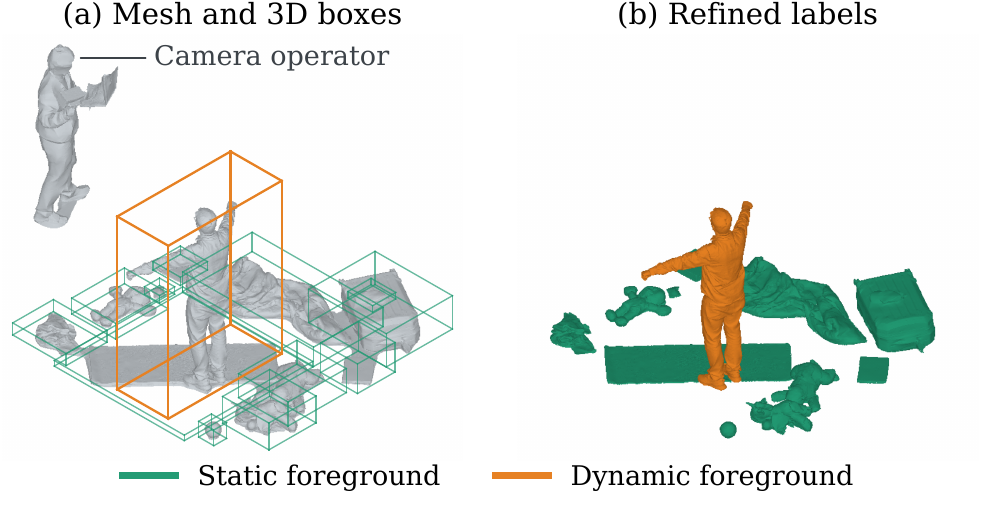}
    \caption{\textbf{Geometry Retrieval and Segmentation.}
    \textbf{Left}: the reconstructed scene and initial 3D boxes are given.
    \textbf{Right}: the refined mesh labels after
    segmentation refinement, component cleanup, and manual corrections.
    The participating person is dynamic; the surrounding props are static.
    Both panels use the same viewpoint and scale.}
    \label{supp:fig:data-labeling}
\end{figure}

Reference surfaces serve as the geometric ground truth for evaluating
reconstructions from the handheld input.
Each surface is labeled into static foreground, dynamic foreground, and excluded geometry.
\paragraph{Reconstruction.}
We reconstruct the surfaces from the studio views with
ProbeSDF~\cite{toussaint2025probesdf}, once per second (every 25 studio frames) within each sequence. 
The resulting surfaces contain the foreground objects, including the camera operator and recording equipment. 
We use a voxel spacing of 2\,mm while running ProbeSDF.
\paragraph{Segmentation}
We call scene content static if it does not move during the sequence and
dynamic if it moves at some point, such as people and manipulated objects.
We label each face of the reconstructed meshes as static, dynamic, or
excluded. 
We initialize the geometry labels using 3D bounding boxes, which
provide a fast and coarse annotation.
We then refine regions with
SAM3~\cite{carion2026sam3} by using an automatic prompting strategy based on the initial 3D boxes, which provide 2D box prompts and positive clicks. 
Finally, we remove small disconnected components and apply manual corrections. 
Figure~\ref{supp:fig:data-labeling} illustrates the initial 3D boxes and
the resulting static and dynamic labels, with the camera operator excluded.
To segment the studio cameras, we project this labeled geometry onto them.
\section{Limitations}
\label{supp:limitations}
\begin{figure}[ht]
\centering
\setlength{\tabcolsep}{2pt}
\small
\begin{tabular}{@{}ccc@{}}
Frame 100 & Frame 300 & Frame 549 \\
\includegraphics[width=0.32\linewidth]{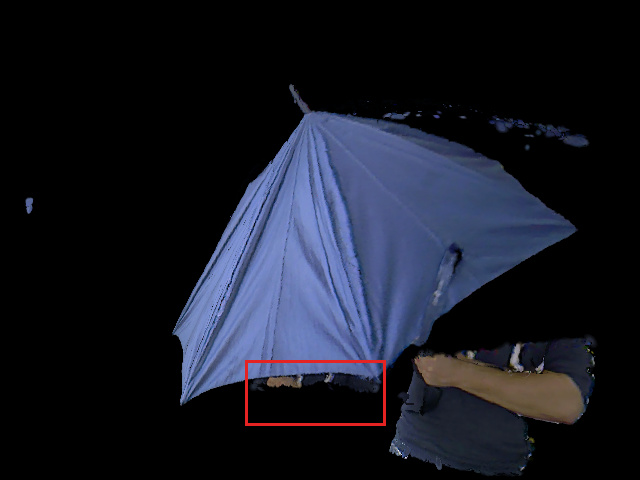} &
\includegraphics[width=0.32\linewidth]{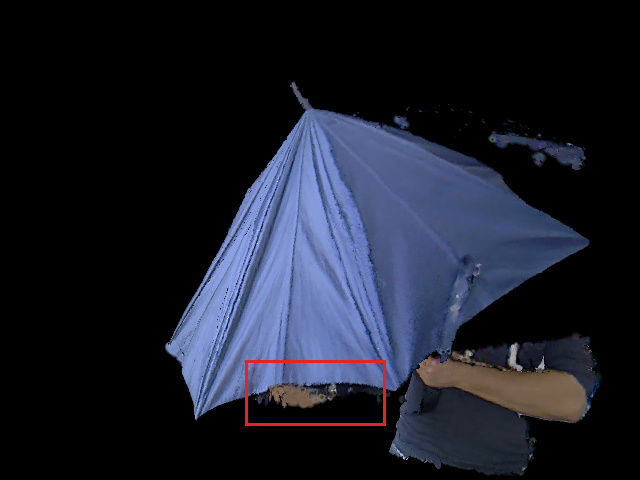} &
\includegraphics[width=0.32\linewidth]{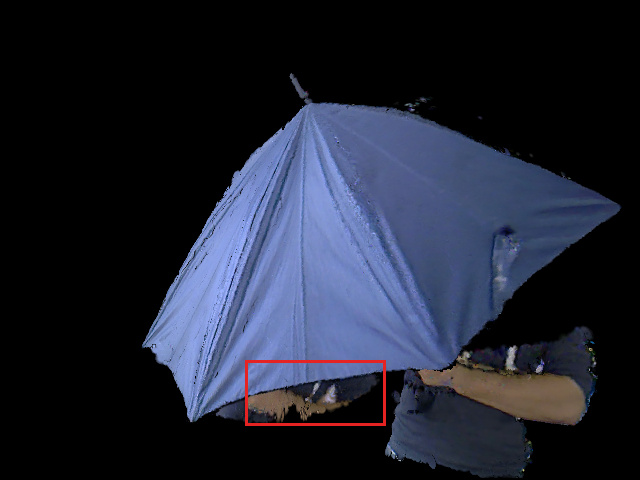}
\end{tabular}
\caption{\textbf{Limitations:} Appearance leakage on the Umbrella sequence.}
\label{supp:fig:appearance-leakage}
\end{figure}

Like other dynamic reconstruction methods, our approach remains susceptible to tracking errors. 
We reduce these through forward–backward consistency checks for optical flow, CoTracker confidence filtering, and distance and normal based correspondence rejection, however, tracking errors can still occur.
Separately, ambiguous surface–Gaussian associations near boundaries can cause color leakage onto neighboring surfaces, as shown in Fig.~\ref{supp:fig:appearance-leakage}.
Future work could investigate keyframe-based optimization to improve appearance consistency.

\end{document}